\let\savedbibliographystyle\bibliographystyle
\renewcommand{\bibliographystyle}[1]{}
\documentclass[pdflatex,sn-nature]{sn-jnl}
\let\bibliographystyle\savedbibliographystyle

\usepackage{lmodern}
\usepackage{graphicx}
\usepackage{bookmark}
\usepackage{amsmath,amssymb,amsfonts}
\usepackage{booktabs}
\usepackage{multirow}
\usepackage{xcolor}
\usepackage{xspace}
\usepackage[title]{appendix}
\usepackage{longtable}
\usepackage{array}
\usepackage{colortbl}

\newcommand{\method}{BIG-FOMO\xspace}
\newcommand{\dataset}[1]{\par\noindent\textbf{#1.}~}

\newcounter{extfig}
\newcounter{savedfig}
\newenvironment{extfigure}[1][p]{\setcounter{savedfig}{\value{figure}}\setcounter{figure}{\value{extfig}}\begin{figure*}[#1]\renewcommand{\figurename}{Extended Data Fig.}}{\end{figure*}\setcounter{extfig}{\value{figure}}\setcounter{figure}{\value{savedfig}}}

\makeatletter
\newcommand{\consortiamark}{\g@addto@macro\artauthors{$^{\ddagger}$}}
\gdef\@presentaddresstxt{}
\makeatother

\unnumbered

\begin{document}

\title[Scaling Enables Generalist Brain MRI Foundation Models]{Scaling Enables Generalist Brain MRI Foundation Models}

\author[1,2]{\fnm{Asbj{\o}rn} \sur{Munk}}
\email{asmu@di.ku.dk}
\equalcont{These authors contributed equally to this work.}

\author[1,2,3]{\fnm{Stefano} \sur{Cerri}}
\email{stce@di.ku.dk}
\equalcont{These authors contributed equally to this work.}

\author[1,2]{\fnm{Jakob} \sur{Ambsdorf}}
\email{jaam@di.ku.dk}
\equalcont{These authors contributed equally to this work.}

\author[1,2]{\protect\linebreak[4]\fnm{Daniel} \sur{Penchev}}

\author[1,2]{\fnm{Pablo} \sur{Rocamora Garc{\'i}a}}

\author[1,2]{\fnm{Sebastian N{\o}rgaard} \sur{Llambias}}

\author[3,4]{\fnm{Michael Eriksen} \sur{Benros}}

\author[5,6]{\fnm{Juan Eugenio} \sur{Iglesias}}

\author[1,2]{\fnm{Mads} \sur{Nielsen}}\consortiamark

\presentaddress{$^{\ddagger}$Data used in this study were in part obtained from the ADNI, AIBL, HABS-HD, U.S.\ POINTER, 4RTNI, FTLDNI, MCSA and neuGRID studies. Their investigators contributed to the design and implementation of the respective studies and/or provided data, but did not participate in the analysis or writing of this report. More information in \hyperref[sec:consortia]{Consortia}.}

\affil[1]{\orgdiv{Department of Computer Science},
  \orgname{University of Copenhagen},
  \orgaddress{\city{Copenhagen}, \country{Denmark}}}

\affil[2]{\orgname{Pioneer Centre for AI},
  \orgaddress{\city{Copenhagen}, \country{Denmark}}}

\affil[3]{\orgdiv{Copenhagen Research Centre for Biological and Precision Psychiatry},
  \orgname{Mental Health Centre Copenhagen, Copenhagen University Hospital},
  \orgaddress{\city{Copenhagen},
    \state{Capital Region of Denmark}, \country{Denmark}}}

\affil[4]{\orgdiv{Department of Clinical Medicine, Faculty of Health and Medical Sciences},
  \orgname{University of Copenhagen},
  \orgaddress{\city{Copenhagen}, \country{Denmark}}}

\affil[5]{\orgdiv{Athinoula A. Martinos Center for Biomedical Imaging},
  \orgname{Massachusetts General Hospital and Harvard Medical School},
  \orgaddress{\city{Boston}, \state{Massachusetts}, \country{USA}}}

\affil[6]{\orgdiv{Computer Science and Artificial Intelligence Laboratory},
  \orgname{Massachusetts Institute of Technology},
  \orgaddress{\city{Boston}, \state{Massachusetts}, \country{USA}}}

\abstract{Foundation models have emerged as generalists in vision and language, yet brain MRI foundation models typically excel at either classification or segmentation, but not both. Here we show that scale overcomes this trade-off. We introduce \method, a family of 3D vision transformers with up to 1B parameters, pretrained on 2.8M scans from 981 public sources at native resolution.
Across 30 tasks, \method outperforms 15 existing methods in overall rank and achieves state-of-the-art performance on both classification and segmentation. Controlled experiments show that transformers benefit substantially more from increased model size and pretraining duration than convolutional encoders, particularly for segmentation.
Even with a frozen encoder,
\method achieves state-of-the-art classification and retains 94--98\% of fine-tuned segmentation performance
at a fraction of the compute.
Its advantage over existing methods is largest when limited supervision and domain shift coincide, conditions typical of clinical deployment.
All pretrained models are publicly available on \href{https://huggingface.co/collections/FOMO-MRI/big-fomo}{Hugging Face}.}

\maketitle

Foundation models~\cite{Bommasani2021}, pretrained on broad data and adapted to a wide range of downstream tasks, now drive progress across fields, from language and natural images to protein modeling and weather forecasting~\cite{lin2023evolutionary, bodnar2025foundation}. This success has been driven by scale, together with self-supervised objectives and architectures able to exploit it, turning these models into generalists that perform strongly across diverse tasks~\cite{brown2020language, oquab2024dinov}. Such generalists are particularly relevant to medicine, where annotated data are scarce and the prospect of a single pretrained encoder that can be efficiently adapted to new tasks and acquisition settings is appealing~\cite{Moor2023,Feng2022}. In brain Magnetic Resonance Imaging (MRI) in particular, a single encoder could serve a wide range of clinical applications, from detecting neurodegenerative disease to precisely delineating tumors and stroke lesions.

Yet, existing brain MRI foundation models remain specialists, excelling at either global, volume-level tasks such as classification, or local, voxel-level tasks such as segmentation, but rarely on both. This reflects a broader design trade-off in 3D medical imaging: global tasks tend to benefit from vision transformers (ViTs)~\cite{DBLP:conf/iclr/DosovitskiyB0WZ21} and global pretraining objectives~\cite{caron2021emerging, Chen2020, Assran2023}, whereas segmentation has generally benefited more from convolutional U-Nets~\cite{ronneberger2015u} and voxel-level reconstruction objectives~\cite{wald2025revisiting,munk2026towards,Wald2025openmind,harsy2026nnfoundation}. Recent ViT-based brain MRI foundation models illustrate this: BrainIAC~\cite{tak2026generalizable}, trained with a global contrastive objective, and NeuroVFM~\cite{kondepudi2026health}, trained with a coarse-grained JEPA objective~\cite{Assran2023}, perform strongly on global tasks but fall well behind the supervised nnU-Net baseline~\cite{Isensee2021} on segmentation (Extended Data Fig.~\ref{extfig:all-results-table}). This has led to proposals to use separate models for global and local tasks~\cite{harsy2026nnfoundation}, leaving open whether a single foundation model can provide strong representations for both.

\begin{figure*}
    \centering
    \includegraphics[width=\linewidth]{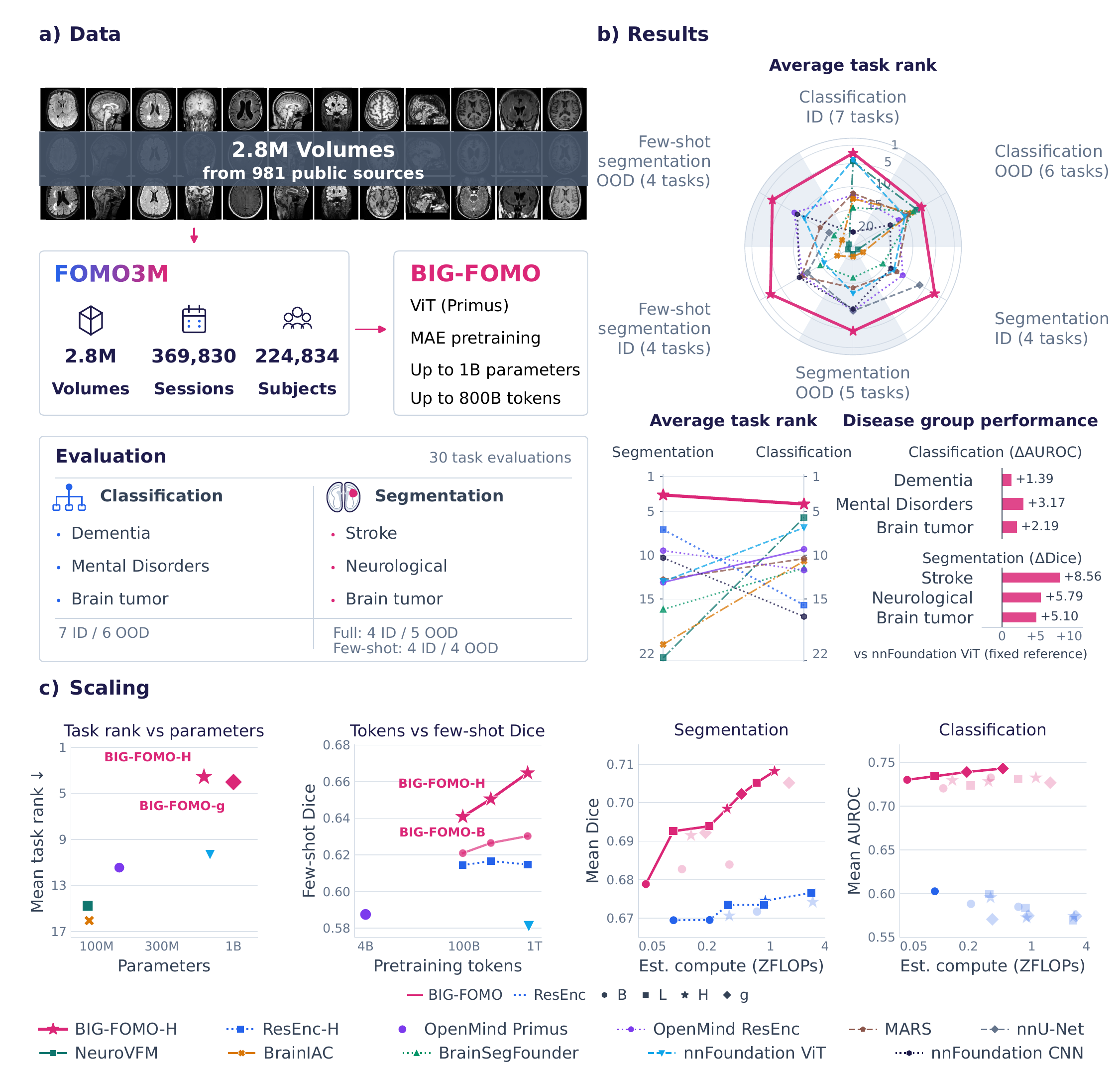}
    \caption{
    \textbf{Scaling enables generalist foundation models for brain MRI.}
    \textbf{a}, Large-scale pretraining on heterogeneous brain MRI:
    FOMO3M comprises 2.8 million brain MRI volumes from 981 public
    sources and is used to pretrain BIG-FOMO models with up to
    one billion parameters, evaluated across 30 downstream tasks.
    \textbf{b}, Scale overcomes the trade-off between local and global tasks:
    While existing foundation models specialize in either classification
    or segmentation, BIG-FOMO achieves state-of-the-art performance
    across both.
    \textbf{c}, Transformers unlock the benefits of scale:
    Increasing model size and pretraining duration substantially
    improves transformers compared with convolutional encoders,
    particularly on segmentation tasks.
    }
    \label{fig:graphical_abstract}
\end{figure*}

Here we show that scale overcomes this trade-off, allowing a single foundation model to achieve state-of-the-art performance on both. We introduce \method (Brain Imaging Generalist Foundation Model), a family of 3D vision transformers~\cite{wald2026primus} in four sizes: \method-B ($\sim$100M parameters), -L ($\sim$330M), -H ($\sim$600M) and -g ($\sim$1B). The models are pretrained with masked autoencoding~\cite{He2022} and augmentation reversal~\cite{munk2024amaes} on FOMO3M, to our knowledge the largest public brain MRI corpus to date, comprising 2.8 million minimally preprocessed scans from 981 sources in 44 countries (Fig.~\ref{fig:graphical_abstract}a; Extended Data Fig.~\ref{extfig:fomo3m}). We evaluate \method across 30 classification and segmentation tasks spanning neurological and psychiatric disorders, brain tumors and stroke, in six settings including few-shot and out-of-distribution evaluation, against 15 existing methods. We also systematically vary model size, pretraining duration, and data scale, comparing transformers with convolutional encoders pretrained on the same data with matched sample budgets.
Three main findings emerge:

\begin{itemize}
    \setlength{\itemsep}{0.5em}
    \item \textbf{\method is state-of-the-art on both task types.} Across all 30 tasks, \method-H achieves a mean task rank of 3.57, compared with 10.33 for the best of 15 existing methods, and ranks first in both classification and segmentation. Even the smallest \method variant outperforms every existing foundation model in overall rank. The larger variants close the gap to the strongest segmentation: they are the only foundation models in our evaluation to surpass nnU-Net~\cite{Isensee2021}, the task-specific reference for medical image segmentation, even with full training data and no domain shift, a setting in which pretraining has rarely helped~\cite{Isensee2024,Wald2025openmind}.
    \item \textbf{Transformers unlock the benefits of scale.} Transformers improve consistently with model size and pretraining duration, most strongly for segmentation, whereas convolutional encoders trained on the same data gain comparatively little. For segmentation, performance is still improving at the longest pretraining duration we tested, suggesting that further scaling could yield additional gains. By contrast, increasing the amount of unique pretraining data yields no consistent gains at fixed sample budgets.
    \item \textbf{\method excels under clinical constraints.} \method operates on heterogeneous MRI acquisitions at native resolution with minimal preprocessing. Even without fine-tuning the encoder, \method achieves state-of-the-art classification and retains 94--98\% of fine-tuned segmentation performance while substantially reducing adaptation compute. Its performance advantage extends to data from previously unseen sites and is particularly pronounced when only a few annotated training cases are available.
    These benefits compound in settings that reflect clinical constraints: \method achieves its largest segmentation gains when limited supervision and domain shift coincide, while requiring only minimal adaptation.
\end{itemize}

\textbf{Together, these results establish \method as the state-of-the-art for brain MRI on both global and local tasks}, showing that a sufficiently scaled reconstruction-based transformer can serve as a generalist foundation model. We release all \method checkpoints on \href{https://huggingface.co/collections/FOMO-MRI/big-fomo}{Hugging Face}, together with code to reconstruct FOMO3M from public sources and to reproduce our pretraining and evaluation.

\section{Results}\label{sec:results}

\subsection{\method achieves state-of-the-art performance on global and local tasks}
\label{sec:results-performance}

\begin{figure*}[t!!!]
    \centering
    \includegraphics[width=\linewidth]{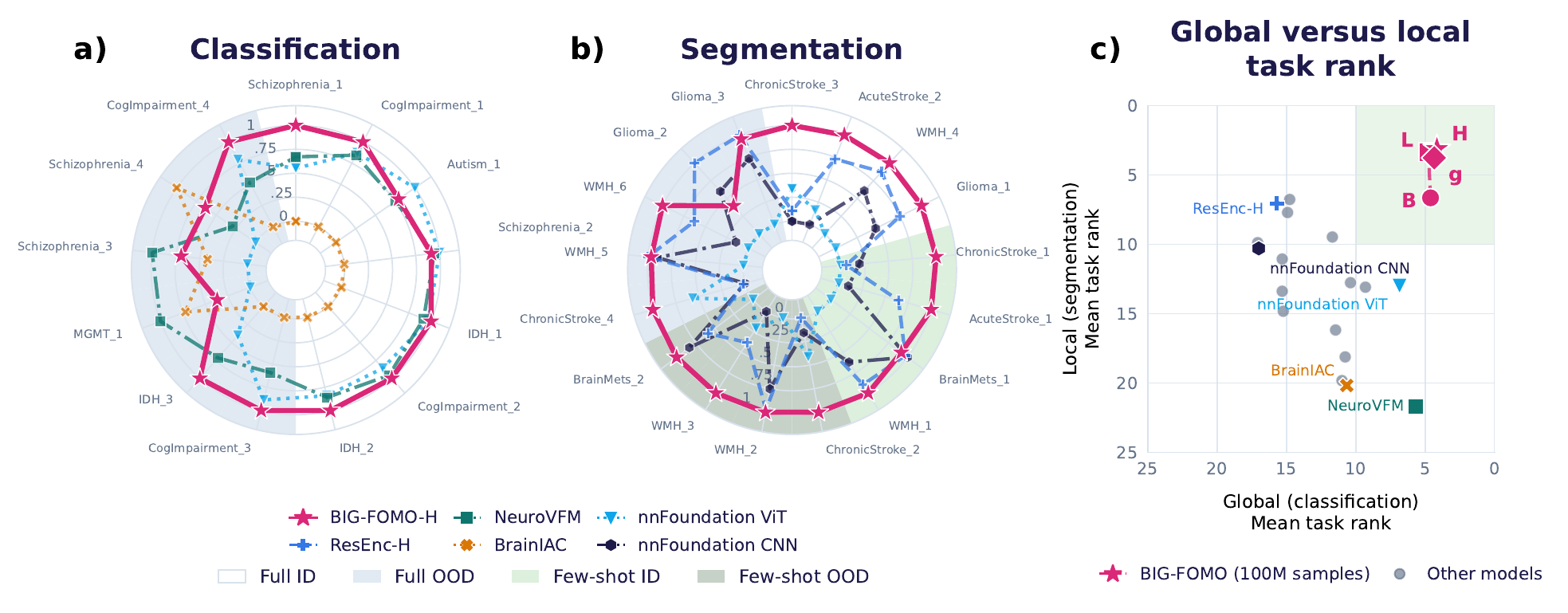}
    \caption{\textbf{BIG-FOMO overcomes the trade-off between global and local tasks.}
    \textbf{a, b,} BIG-FOMO-H achieves strong performance across 13 classification and 17 segmentation tasks, including few-shot and out-of-distribution (OOD) settings. Task-level AUROC and Dice scores are independently min--max normalized using the models displayed in each radar plot. Sector backgrounds indicate evaluation settings. \textbf{c,} While existing foundation models tend to specialize in either classification or segmentation, all BIG-FOMO variants achieve strong performance across both task types. Mean task ranks are calculated across all evaluated models, with lower ranks indicating better performance. Connected pink markers show BIG-FOMO-B, -L, -H and -g pretrained with 100 million samples. Green background marks mean ranks of 10 or better in both task types.}
    \label{fig:sota}
\end{figure*}

To test whether \method serves as a general-purpose foundation model, we evaluated it on 30 segmentation and classification tasks and compared it with 15 existing models (Extended Data Fig.~\ref{extfig:evaluation}). The evaluation comprises 13 classification and 17 segmentation tasks over six evaluation settings: both classification and segmentation were evaluated in-distribution (ID) and out-of-distribution (OOD), and segmentation was additionally evaluated with the full training data and within a few-shot regime. Classification was performed with a lightweight probe on the frozen encoder (\hyperref[sec:methods]{Methods}). Across these evaluations, \method-H achieved the best overall mean task rank of 3.57, substantially outperforming the strongest existing model, nnFoundation ViT with 10.33 (Fig.~\ref{fig:sota}; Extended Data Figs.~\ref{extfig:all-results-table} and~\ref{extfig:rank-summary}). Even \method-B, the smallest variant with approximately 100 million parameters, outperformed all existing models in overall mean task rank (5.77), demonstrating strong performance across global and local tasks already at smaller model sizes.

Evaluation settings with full finetuning data and no domain shift favor supervised baselines leveraging task-specific adaptation such as nnU-Net the most~\cite{Isensee2024,Wald2025openmind}, where it leads over all existing foundation models in our evaluation. While the smallest variant, \method-B, remained slightly below it (0.718 vs. 0.721 for nnU-Net), scaling to \method-H achieves a mean Dice of 0.730 (Fig.~\ref{fig:scaling}). Scaling thus closes the gap between generalist foundation models and task-specific architectures, even in settings most favorable to the latter. Out of distribution and with few training cases, the gap to nn-UNet widened, reaching 0.660 versus 0.494 in few-shot OOD segmentation.

The advantages of \method extended to more challenging evaluation settings involving distribution shift and limited supervision. In OOD classification, \method-H achieved a mean AUROC of 0.647 compared with 0.631 for the strongest baseline, while in OOD segmentation it reached a mean Dice of 0.761 compared with 0.732 for nnFoundation CNN, the strongest existing foundation model. The advantages were particularly pronounced in few-shot segmentation, where \method-H achieved a mean Dice of 0.669 ID and 0.660 OOD, compared with 0.632 and 0.607 for the strongest non-\method baselines, respectively.

Existing foundation models generally showed less balanced performance across global and local tasks (Fig.~\ref{fig:sota}). For example, NeuroVFM performed strongly on classification (mean ID task rank 4.57) but ranked substantially lower on segmentation (21.75), whereas nnFoundation CNN conversely ranked higher on segmentation (13.50) than classification (19.86). In contrast, \method-H achieved mean ID task ranks of 2.71 and 2.50 for classification and segmentation, respectively, with similarly strong performance under distribution shift. Together, these findings demonstrate that a single pretrained vision foundation model can act as a generalist, providing transferable representations for both global and local brain MRI analysis.

\subsection{Transformers unlock the benefits of scale}

\label{sec:results-scaling}

\begin{figure*}[!t]
    \centering
    \includegraphics[width=\linewidth]{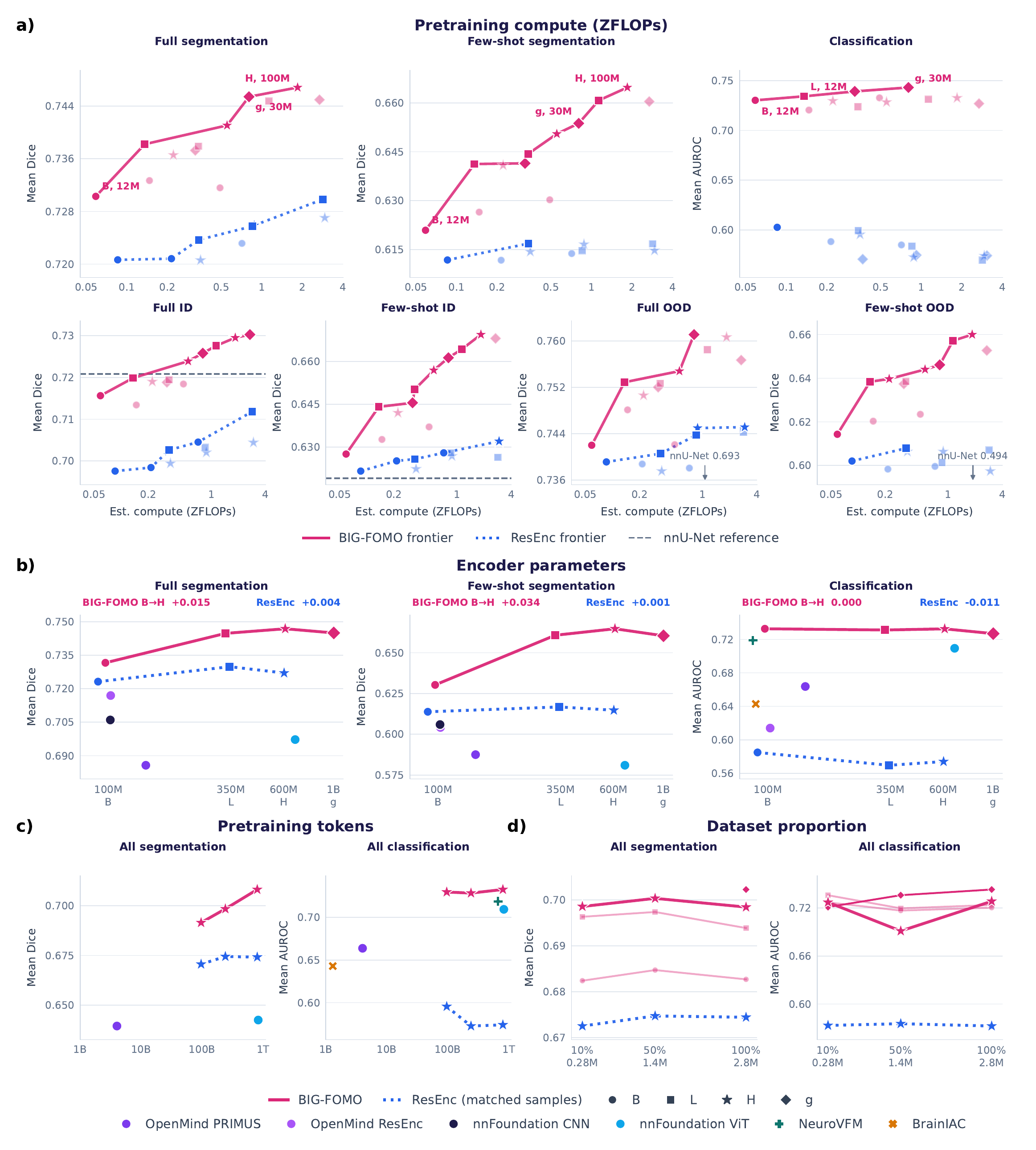}
\caption{
\textbf{Effects of scaling \method.}
\textbf{a,} Increasing pretraining compute widens the performance
advantage of BIG-FOMO over convolutional encoders, particularly
for few-shot segmentation. Lines show
compute frontiers per architecture, with faint markers indicating checkpoints
below the frontier. As the only foundation model evaluated, BIG-FOMO
surpasses nnU-Net even with full training data and no domain
shift, demonstrating that a generalist model can
outperform strong task-specific baselines in its most favorable setting given sufficient scale.
\textbf{b,} Increasing model size substantially improves
segmentation performance for BIG-FOMO, whereas convolutional
encoders benefit comparatively little. Annotations are
absolute performance changes from B to H at 100M pretraining samples.
\textbf{c,} Segmentation continues to benefit from longer
pretraining, whereas classification performance saturates
earlier. BIG-FOMO-H and ResEnc-H are compared at matched
sample counts, with ResEnc exposure expressed in BIG-FOMO
token equivalents.
\textbf{d,} Increasing the number of unique pretraining scans
does not consistently improve downstream performance at a
fixed budget of 30M pretraining samples.
Segmentation performance is reported as mean Dice and
classification performance as mean AUROC, with equal
weighting of task evaluations.
}
    \label{fig:scaling}
\end{figure*}

We investigated how downstream performance depends on three dimensions of pretraining scale: model size, pretraining duration, and the amount of pretraining data. Each was varied independently, both for \method and for a convolutional encoder (ResEnc) pretrained on the same data with the same number of samples (Fig.~\ref{fig:scaling}; \hyperref[sec:methods]{Methods}). Increasing model size and pretraining duration substantially improved \method, particularly on segmentation tasks, whereas the convolutional encoders showed much smaller gains. Consequently, the performance advantage of \method over ResEnc generally increased with pretraining compute.

Increasing model size from \method-B to \method-H improved performance by 0.015 Dice in full-data segmentation and 0.034 Dice in few-shot segmentation, whereas classification performance remained unchanged. Scaling further to the 1B-parameter \method-g, which is wider but equally deep, did not yield additional improvements in aggregate classification or segmentation performance. Longer pretraining further improved segmentation performance, with gains remaining evident at the longest training duration evaluated. In contrast, scaling ResEnc from B to H improved full-data and few-shot segmentation by only 0.004 and 0.001 Dice, respectively, while classification performance decreased by 0.011 AUROC.

At fixed training sample budgets, increasing the amount of pretraining data had no consistent effect on downstream performance (Fig.~\ref{fig:scaling}d). Segmentation performance remained relatively stable across dataset proportions, while classification showed more variable responses across model sizes. Unlike increases in model size and pretraining duration, increasing the number of unique pretraining scans therefore did not yield systematic improvements within the compute budgets evaluated.

The most efficient use of compute also differed between task families. For segmentation, the best model at each compute budget was progressively larger (with the exception of \method-g), indicating that model size and pretraining duration should be scaled together. For classification, performance plateaued beyond about 1~ZFLOP, and the best result was obtained with \method-g after 30 million samples.

\begin{figure*}[t!!]
    \centering
    \includegraphics[width=\linewidth]{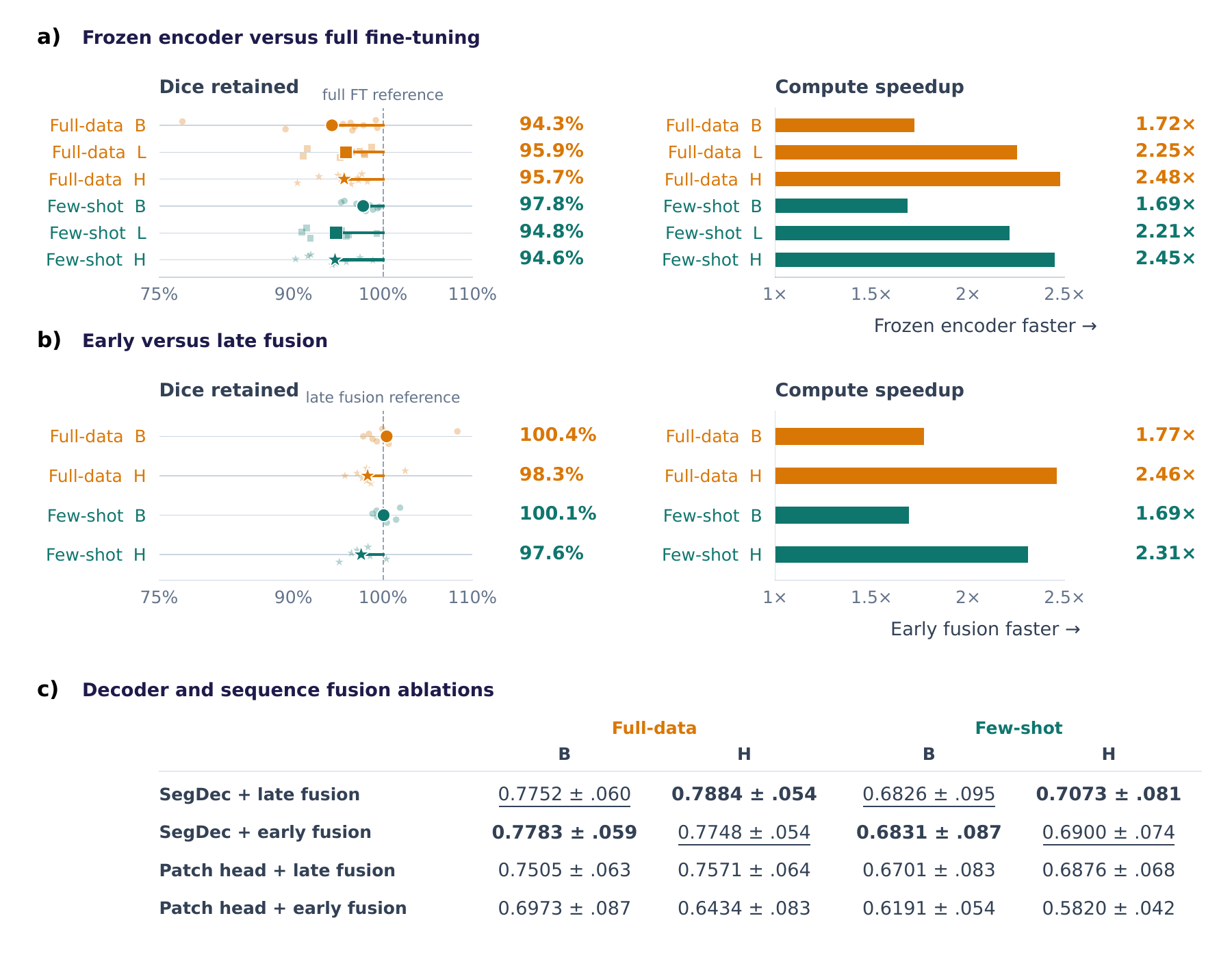}
\caption{\textbf{Efficient adaptation of \method to segmentation tasks.} Frozen encoder-finetuning and early-fusion are two strategies to substantially reduce the compute budget required for segmentation adaptation under minor performance degradation. Compute is estimated as mean training FLOPs per $160^3$ multisequence crop equally weighted over the datasets.
\textbf{a,} Frozen-encoder adaptation relative to full end-to-end fine-tuning for \method-B, -L and -H. With a frozen encoder, 94.3\%-97.8\% of segmentation performance is retained, while yielding a compute speedup of up to 2.48x.
\textbf{b,} Early fusion relative to late fusion for \method-B and -H using the SegDec decoder. Early fusion provides similar performance for base-size models, while providing a 2.46x speedup on full-data finetuning.
\textbf{c,} Sequence fusion and segmentation decoder ablation for \method-B and H. Mean Dice $\pm$ sample standard deviation across seven full-data or six few-shot multi-sequence tasks. The best mean in each model/regime column is bold and the second best is underlined. Compared to the simple patch head decoder used in prior work~\cite{wald2026primus,harsy2026nnfoundation}, SegDec achieves strong performance using early fusion, allowing for more efficient adaptation in multi-sequence settings.}
    \label{fig:frozen_ft}
\end{figure*}

\subsection{Efficient adaptation of \method to segmentation}
\label{subsec:frozen-enc}

Given the strong performance of \method across global and local tasks, we investigated whether task-specific fine-tuning of the pretrained encoder is at all necessary. All classification experiments already relied on frozen encoders with lightweight probes. For segmentation, we compared end-to-end fine-tuning with freezing the encoder and training only the decoder and fusion layers, for \method-B, -L and -H across full-data and few-shot segmentation, both ID and OOD (Fig.~\ref{fig:frozen_ft}a). Freezing the encoder retained 94--98\% of the fine-tuned Dice, while reducing training compute by up to 2.48$\times$. Although some individual tasks benefited more from full fine-tuning, adapting only the decoder is often sufficient.

Compute can be reduced further for multi-sequence tasks. By default, each MRI sequence is passed separately through the encoder, and the features are combined before the decoder (late fusion). Stacking the sequences as input channels instead (early fusion) trained 1.69--2.46$\times$ faster while retaining 97.6--100.4\% of the Dice of late fusion (Fig.~\ref{fig:frozen_ft}b), with the largest gap for \method-H, offering a cheaper alternative when compute is limited.

Such lightweight adaptation, however, depends on the decoder. Because each transformer token covers $8^3$ voxels, the encoder features alone lack the spatial detail needed for voxel-level segmentation. We therefore introduce SegDec, a convolutional decoder that mixes transformer and local image features at every decoding stage (Extended Data Fig.~\ref{extfig:segdec}; Methods). Replacing SegDec with a simple patch-wise decoder head reduced
mean Dice for both \method-B and \method-H, particularly when using the more efficient early fusion strategy, where mean Dice for \method-H decreased from 0.775 to 0.643 in full-data segmentation and from 0.690 to 0.582 in few-shot segmentation (Fig.~\ref{fig:frozen_ft}c). Taken together, and using an appropriate decoder, a single frozen \method encoder supports both classification and segmentation at a fraction of the cost of full end-to-end fine-tuning.

\section{Discussion}\label{sec:discussion}

Previous brain MRI foundation models have shown a trade-off between global and local tasks, typically excelling at one at the expense of the other. Here, we show that a single transformer pretrained with a reconstruction-based objective can serve as a generalist, achieving state-of-the-art performance across both segmentation and classification. While even our smallest model outperformed existing foundation models in overall mean task rank, joint scaling of model size and pretraining duration was the key to further improving performance, particularly on segmentation tasks.

Once sufficiently scaled, \method also surpassed nnU-Net~\cite{Isensee2021}, the reference for supervised medical image segmentation in the least favorable comparison, with full training data and no domain shift (Fig.~\ref{fig:scaling}a). In this setting, foundation models have rarely demonstrated benefits over strong supervised and task-adaptive baselines~\cite{Isensee2024,Wald2025openmind}. Recently, in a large-scale benchmark~\cite{harsy2026nnfoundation}, the only foundation model to do so was a convolutional network fine-tuned within the nnU-Net framework, while \method used the same fine-tuning recipe for all segmentation tasks. That model, however, ranked low on our classification evaluation, whereas \method led in both task types, further highlighting the need for scalable architectures such as the vision transformer to provide a single generalist model.

Our results have implications for how brain MRI foundation models should be pretrained. When pretrained on the same data and with a comparable sample budget, transformers benefited from additional scale whereas convolutional encoders mostly did not, and segmentation performance was still improving at the longest pretraining duration. Vision transformers are therefore demonstrated to be a scalable architecture for future brain MRI foundation models. However, gains for classification saturated earlier than for segmentation. Further, increasing model size from \method-H to \method-g brought no further gains in either task category, which may reflect our particular scaling strategy. Future studies should investigate how model depth,
width and pretraining duration can be jointly scaled and how hyperparameters need to be adapted at larger scale.

The role of the pretraining data is less clear. At a fixed compute budget, reducing the amount of pretraining data had no consistent effect on downstream performance. Whether additional data becomes beneficial at larger compute budgets, as observed in natural images~\cite{Xie2023data}, and how dataset composition, including diversity across sites, scanners, and populations, influences downstream performance remain open questions.

The results of this study also have implications for clinical deployment. Because \method performs strongly on both global and local tasks, its pretrained encoder can be shared across tasks and kept frozen, with only a lightweight probe trained for classification or a decoder for segmentation (Fig.~\ref{fig:frozen_ft}). Adapting \method to a new task is therefore inexpensive, an important consideration for clinical deployment, as models may be extended to new tasks and updated as patient populations and scanners change~\cite{Feng2022,Moor2023}. Clinical settings also typically offer few annotated cases, particularly for rare diseases~\cite{willemink2020preparing}, and involve scans that vary across hospitals and scanners~\cite{finlayson2021clinician}. \method outperformed existing models in both settings, when trained on few cases and when tested on data from unseen sites (Fig.~\ref{fig:sota}). While our evaluation establishes generality across classification and segmentation, future studies should investigate whether this extends to other task types, such as radiological report generation, and whether the observed benefits translate to prospective clinical settings.

We made all models publicly available, along with the code to assemble the pretraining data and run the evaluations. By combining state-of-the-art performance across global and local tasks with efficient adaptation to new settings, \method provides a foundation for scalable brain MRI analysis, in which a single pretrained representation can support diverse tasks and adapt to evolving clinical needs.

\begingroup
\renewcommand{\bibsection}{
\endgroup

\newpage

\phantomsection\label{sec:methods}
\section{Methods}

\subsection{FOMO3M pretraining corpus}\label{sec:methods-data}

FOMO3M comprises 2,800,476 brain MRI scans from 369,830 sessions and 224,834 subjects, drawn from 981 public datasets acquired in 44 countries on six continents and combining curated research cohorts with clinical imaging datasets (Extended Data Figs.~\ref{extfig:fomo3m} and~\ref{extfig:FOMO3Mdatasets}). Acquisition conditions are highly heterogeneous: about half the scans are 2D acquisitions, slice thickness ranges from submillimeter to 7~mm, and field strength ranges from 0.3 to 7T, with 38\% of scans acquired at 1.5T. Scans were acquired with more than 100 scanner models from nine manufacturers and cover 17 sequence types. The population spans the full lifespan and includes healthy controls and patients with brain tumors, dementia, stroke, and psychiatric and neurological disorders.

\medskip
\noindent \textbf{Data sources.} All datasets are publicly available, either directly or through the access procedures of the respective data providers (Extended Data Fig.~\ref{extfig:FOMO3Mdatasets}). FOMO3M combines FOMO300K~\cite{Cerri2026, FOMO300K, Labella2023, Adewole2026, baid2021, Moawad2024, Kazerooni2024, Simpson2019, Menze2014, Bakas2017, Bakas2018, IXI, Tobe2022, ClevelandCCF, Wogu2025, CUNMET, ACPI, ADHD200, Alkemade2020, Forstmann2014, Geeraert2020, Haast2021, Valdes2021, Reynolds2020, CoRR, HBN-SSI, Biswal2010, Alexander2017, BeijingEnhanced, Akinci2023, Lyu2023, SLIM, TaoWu, Mcnabb2025, Wayne, Chadha2025, Chadha2025b, YaleHighRes, Marcus2007, Marcus2010, Buckner2014, VanEssen2013, Sotiropoulos2013, Karayanidis2016} with 30 additional large-scale research and clinical cohorts: BIND~\cite{Maschke2026}, MR-RATE~\cite{MRRATE}, ADNI~\cite{Mueller2005, Jack2008}, HABS-HD~\cite{Bryant2021, Petersen2025}, PPMI~\cite{Marek2011}, U.S.\ POINTER~\cite{Baker2024}, OASIS-3~\cite{Lamontagne2019}, NACC~\cite{Beekly2007}, SCAN~\cite{SCAN}, FTLDNI (NIFD)~\cite{NIFD}, A4/LEARN~\cite{Sperling2014, Sperling2020}, IDEAS~\cite{Rabinovici2019}, PREVENT-AD~\cite{Breitner2016}, AIBL~\cite{Ellis2009}, ADNI-DOD~\cite{Weiner2014}, 4RTNI~\cite{4RTNI}, ICBM~\cite{Mazziotta2001}, CHCP~\cite{Ge2023}, BHRC~\cite{Salum2015}, NSPN-U-Change~\cite{Kiddle2018}, PNC~\cite{Satterthwaite2014, Satterthwaite2016}, ISYB~\cite{Gao2022, Gao2025}, MGH CDMD~\cite{Tian2022}, MIRIAD~\cite{Malone2013}, EDEN2020~\cite{Castellano2020, Pieri2021}, Healthy MR Database~\cite{Bullitt2005}, HCP (MGH)~\cite{Fan2016}, BCBM RadioGenomics~\cite{Taha2025, Taha2025b}, CCNP~\cite{Liu2021} and EDEN2020 Healthy~\cite{Castellano2019}. Two clinical datasets, BIND and MR-RATE, contribute 70\% of the scans and 54\% of the sessions and subjects, and are the main source of routine clinical acquisitions in the corpus. Any researcher with access to the original datasets can reconstruct FOMO3M using our released code (see Data availability and Code availability).

\medskip
\noindent \textbf{Data organization.} All datasets were converted to a common structure following the Brain Imaging Data Structure (BIDS)~\cite{Gorgolewski2016}, with one compressed NIfTI file per scan. Datasets distributed in DICOM format were converted with dcm2niix (v1.0.20241211)~\cite{Li2016}. Demographic and clinical information (age, sex, handedness and group) was collected from the participant files or publications of each source, the country of acquisition from the dataset documentation, and acquisition parameters (manufacturer, scanner model, field strength and acquisition type) from the image headers, BIDS sidecar files or dataset documentation, depending on what each source provided. Scans were labeled with BIDS suffixes when the sequence could be identified from the source metadata, which was possible for 83.3\% of scans. Among these, the most frequent were T1-weighted (28\%), diffusion-weighted (DWI; 19\%), T2-weighted (19\%) and fluid-attenuated inversion recovery (FLAIR; 17\%) images, followed by susceptibility-weighted (7\%) and gradient-echo (5\%) images, with the remaining 5\% spread over 11 further sequence types, including a small number of PET scans (Extended Data Fig.~\ref{extfig:fomo3m}k).

\medskip
\noindent \textbf{Preprocessing.} To preserve the original image characteristics, all scans were preprocessed with the minimal pipeline of FOMO300K~\cite{Cerri2026}. Scans were reoriented to right--anterior--superior (RAS) orientation and kept at their native resolution, without registration to a common template, resampling or skull stripping. As the encoder expects a single volume, four-dimensional acquisitions were converted to 3D volumes: diffusion-weighted acquisitions were reduced to one image per b-value shell, and multi-volume perfusion acquisitions to a single volume (see~\cite{Cerri2026} for details). Scans with fewer than 15 slices were discarded, and functional MRI, field maps and \textit{ex vivo} scans were excluded.

\medskip
\noindent \textbf{Metadata.} For the dataset statistics reported throughout this paper, metadata were harmonized across sources with rule-based mappings. Ages given in different units or as ranges were converted to years, sex and handedness labels were mapped to standard categories, manufacturer names were unified across spelling variants, and field strengths were converted to tesla. Values that could not be interpreted were treated as missing. Group labels reported by the source datasets, which may reflect a diagnosis, a study arm or reported medical history, were mapped by keyword matching to seven categories: brain tumor, stroke, dementia, neurological disorders, mental disorders, preclinical or prodromal stage, and controls, with labels matching none of these assigned to ``Others''. Sessions matching several categories were assigned to one, ordered by the expected extent of structural changes on MRI: brain tumor $>$ stroke $>$ dementia $>$ neurological disorders $>$ mental disorders $>$ preclinical/prodromal $>$ controls. All mappings are available in our released code (see Code availability).

\subsection{Architecture}\label{sec:methods-architecture}

All \method encoders use the Primus architecture~\cite{wald2026primus}, a 3D vision transformer (ViT) built from EVA-02 blocks~\cite{Fang2024}. A strided convolution divides an input into non-overlapping tokens of $8\times8\times8$ voxels. The position of the token is provided by a learned absolute embedding added to the tokens and by 3D rotary position embeddings~\cite{su2024roformer} applied in every attention layer. The patch embedding takes a single input channel, so each MRI sequence is encoded separately and multi-sequence inputs are combined after the encoder. We trained four model sizes,
with 97 (B), 331 (L), 610 (H), and 978 (g) million encoder parameters, respectively. All checkpoints are released (see Code availability).

\subsection{Self-supervised pretraining}\label{sec:methods-pretraining}

\begin{extfigure}
    \centering
    \includegraphics[width=\linewidth]{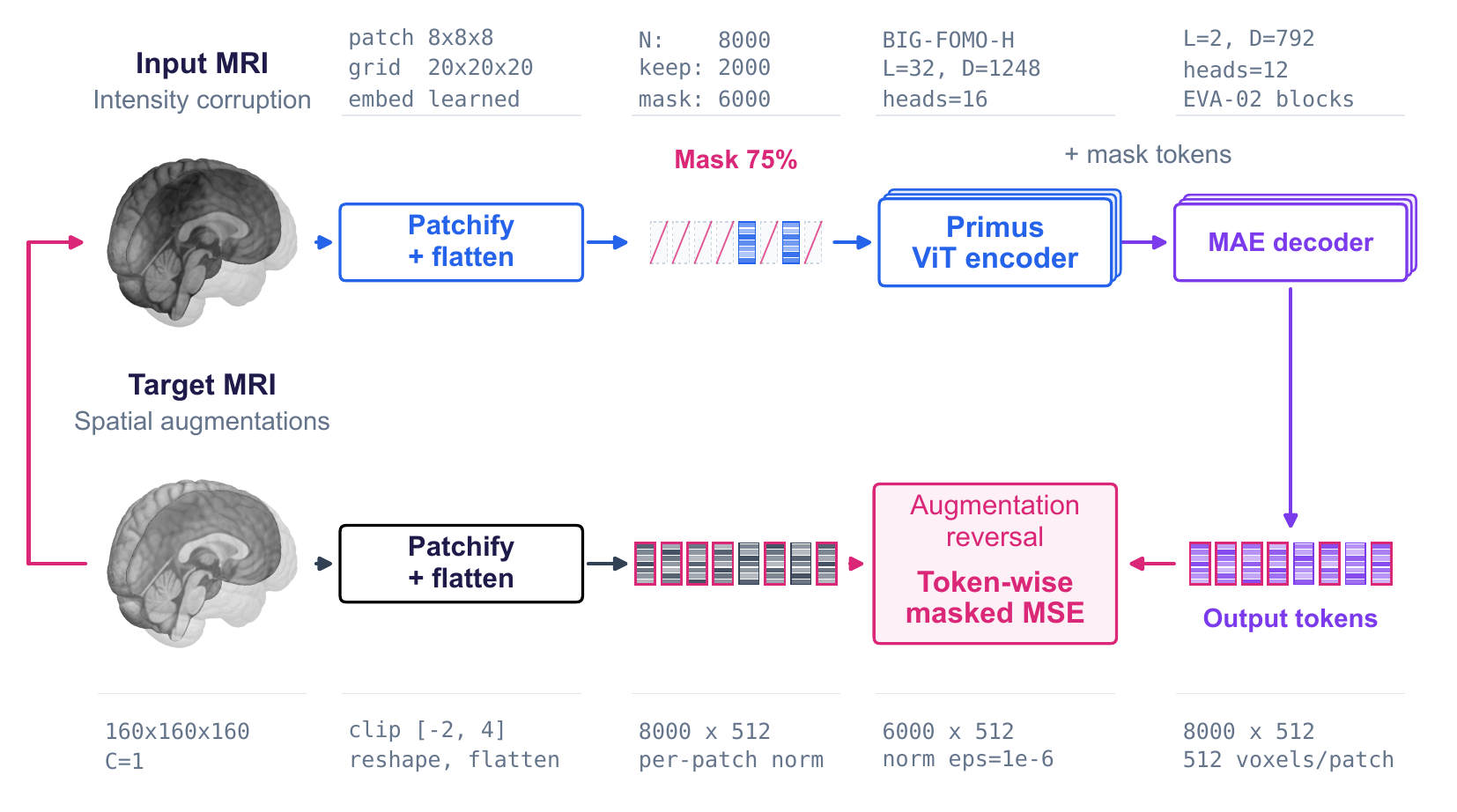}
    \caption{
    \textbf{Self-supervised pretraining via masked image
    reconstruction with augmentation reversal.}
    Spatial augmentations are applied to a $160^3$ MRI crop,
    followed by intensity corruptions applied only to the
    encoder input. The input is divided into non-overlapping
    $8^3$ patches, of which 75\% are randomly masked.
    The Primus vision transformer processes only the 2,000
    visible tokens. A lightweight MAE decoder combines the
    encoded representations with learned mask tokens to
    reconstruct the original image content. The pretraining
    objective minimizes the mean squared error between
    predicted and per-patch normalized target intensities
    over the masked patches, encouraging the encoder to
    learn representations invariant to intensity corruptions
    and equivariant to spatial transformations.
    The encoder configuration shown corresponds to BIG-FOMO-H,
    while the decoder architecture is shared across all model sizes.
    }
    \label{extfig:amaes}
\end{extfigure}

\method encoders were pretrained with a masked autoencoder (MAE) objective~\cite{He2022}, modified so that the network reconstructs clean image content from a masked and artifact-corrupted input \cite{munk2024amaes} (see Extended Data Fig.~\ref{extfig:amaes}). For each sample, a scan $v$ was drawn uniformly, z-score normalized, cropped to a random $160^3$ region, and augmented by spatial transforms (rotation ($p=0.2$; up to $10^\circ$ about each axis) and scaling ($p=0.2$; factor 0.85--1.15)), giving $u$. To ensure stable pretraining, the reconstruction target was clipped $y=\operatorname{clip}(u,-2,4)$, and the network input was corrupted using intensity-based augmentations,
\begin{equation}
  \tilde{x} = (c_J\circ\dots\circ c_1)(u),
  \label{eq:corruption}
\end{equation}
in which each transform $c_j$ was applied independently with probability $p_j$ and otherwise acted as the identity. The target was copied from $u$ before any corruption was applied, so the reconstruction is invariant to intensity-based transforms and covariant to spatial transforms. The intensity-based transforms were Gaussian blurring ($p=0.1$), a smooth multiplicative bias field ($p=0.2$), gamma transformation of intensities ($p=0.2$), motion ghosting ($p=0.1$), Gibbs ringing ($p=0.1$), simulated low resolution by down- and upsampling ($p=0.1$), and multiplicative and additive noise ($p=0.1$ each). The objective thus combines masked prediction with artifact removal. This encourages \method to represent the underlying image content while reducing its dependence on nuisance variation from acquisition factors.

Let $\mathcal{M}\subset\{1,\dots,N\}$ be a uniformly random subset containing 75\% of the token positions following \cite{Wald2025openmind}. Masked tokens were removed before the encoder, so the encoder $f_\theta$ processed only the 2,000 visible tokens of $\tilde{x}$. A decoder $g_\phi$ received the encoded tokens with a mask token at each masked position, projected them to width 792, and applied two EVA-02 blocks of width 792 with 12 heads, the same for all model sizes, followed by a linear layer that predicted the voxel intensities of every patch. With $y_i\in\mathbb{R}^{512}$ the target voxels of patch $i$ and $\hat{y}_i$ the prediction, the loss was the mean squared error over masked patches with per-patch normalized targets~\cite{He2022},
\begin{equation}
  \mathcal{L}_{\mathrm{MAE}} = \frac{1}{512\,|\mathcal{M}|}\sum_{i\in\mathcal{M}}\left\lVert \hat{y}_i - \frac{y_i-\mu_i}{\sqrt{\sigma_i^2+\epsilon}} \right\rVert_2^2,
  \label{eq:mae}
\end{equation}
where $\mu_i$ and $\sigma_i^2$ are the mean and variance of $y_i$ and $\epsilon=10^{-6}$.

\medskip
\noindent \textbf{Configuration}. Models were optimized with AdamW~\cite{Loshchilov2019} ($\beta_1=0.9$, $\beta_2=0.98$, $\epsilon=10^{-6}$) at a peak learning rate of $3\times10^{-4}$ and a weight decay of 0.05 (not applied to biases, normalization parameters, and the positional embedding), without gradient clipping and in bfloat16 mixed precision. The learning rate was warmed up linearly over the first 5\% of steps and then decayed to zero with a cosine schedule. The global batch size was kept constant over model sizes at 128. The complete hyperparameter set is listed
in the released configuration files (see Code Availability).

\subsection{Scaling experiments}\label{sec:methods-scaling}

We study scaling along three axes: model size, pretraining data and pretraining duration. Pretraining duration was varied by the number of samples processed, where one sample is a $160^3$ crop: 12M, 30M and 100M samples at a fixed batch size of 128, corresponding to approximately 94k, 234k and 781k optimization steps. Each budget was a separate run with its own learning-rate schedule. All four model sizes were trained at every budget on the full training set. To vary the amount of data at fixed compute, we drew random subsets of 10\% and 50\% of FOMO3M and pretrained on each for 30 million samples. Because the budget was fixed, these runs differ in data repetition: each training scan was seen on average about 107, 21 and 11 times with 10\%, 50\% and 100\% of the data, respectively. On the full data, the 12, 30 and 100 million budgets correspond to about 4, 11 and 36 passes. We estimated pretraining FLOPs by counting encoder–decoder convolution and matrix-multiplication operations per crop (two FLOPs per multiply–accumulate), accounting for masking, and multiplying by the number of training samples, and by three to account for forward and backward computation, following Kaplan et al. 2020~\cite{kaplan2020scaling}.

\subsubsection{Comparing convolutional and transformer baselines}
To compare architecture families under matched conditions, we pretrained convolutional residual encoder U-Nets (ResEnc)~\cite{Isensee2024} on FOMO3M with the same budgets, in four sizes with 90, 345, 602 and 990 million encoder parameters.
For the CNNs, we used a masked-image-modeling variant in which random $4^3$-voxel cubes covering 60\% of the input were set to zero after the corruptions of Eq.~\eqref{eq:corruption}. The U-Net skip connections were removed during pretraining, and the mean squared error was computed over all voxels of the clean target. ResEnc models were optimized with AdamW at a learning rate of $10^{-4}$ and a weight decay of $3\times10^{-5}$, with the same warmup and cosine schedule as \method. For multi-sequence tasks, the ResEnc models were fine-tuned with the sequences stacked as input channels, initializing the first convolution by repeating the pretrained single-channel weights and dividing them by $K$.

\subsection{Segmentation network}\label{sec:methods-segnet}

\textbf{Decoder}. For segmentation, the pretrained encoder was combined with a convolutional decoder modeled on UNETR~\cite{Hatamizadeh2022}, which we call SegDec (Extended Data Fig. \ref{extfig:segdec}).
Because the encoder is not hierarchical, features were taken from blocks at four evenly spaced depths. The block representations were layer-normalized, linearly projected to 256 channels, and arranged on the $20^3$ grid. Each of the three decoder stages halves the number of channels while doubling the spatial resolution with successive transposed convolutions before concatenating the result with one skip feature map, applying a $3\times3\times3$ convolution followed by instance normalization and a leaky ReLU \cite{maas2013leakyrelu}. Each token covers 512 voxels, so encoder features alone struggle to represent boundaries at voxel resolution. SegDec therefore includes a convolutional stem on the raw input, with the $K$ sequences as input channels: three $3\times3\times3$ convolution blocks (strides 1, 2, 2; 16, 32 and 64 channels) yield feature maps at $160^3$, $80^3$ and $40^3$ voxels, each concatenated with the upsampled features and the fused skip of the decoder stage at that resolution. All decoder and stem weights were initialized randomly~\cite{He2015}; only the encoder was initialized from pretraining.

\medskip
\noindent \textbf{Late fusion of MRI sequences}. Many segmentation tasks provide $K>1$ co-registered MRI sequences, whereas the encoder was pretrained on single-channel inputs. Stacking the sequences as input channels would require modifying the pretrained patch embedding. Instead, each sequence $x_k$ was passed separately through the same encoder, and the $K$ token sequences were concatenated along the feature dimension and projected back to the encoder width by a linear layer. The pretrained encoder is therefore used without modification. Because the projection depends on the order of its inputs, the sequence order was fixed for each task. In the design search, sharing encoder weights across sequences performed on par with separate per-sequence encoders at a fraction of the parameters. Encoder compute grows linearly with $K$.

\medskip
\noindent \textbf{Configuration}. Networks were fine-tuned end to end with AdamW ($\beta_1=0.9$, $\beta_2=0.98$, $\epsilon=10^{-6}$) at a learning rate of $1.5\times10^{-4}$ for SegDec, the stem and the fusion projections, a weight decay of 0.05 (not applied to biases, normalization parameters and the positional embedding) and stochastic depth~\cite{Huang2016} increasing linearly with depth to a rate of 0.2 (0.4 for \method-g). Encoder learning rates followed layer-wise decay: each layer was trained at $\gamma=0.65$ times the rate of the layer above, starting from the decoder's    $1.5\times10^{-4}$, with the final normalization, the $L$ blocks, and the embeddings counted as layers. For the 32-block models (\method-H and -G), this decay gives peak learning rates of $10^{-10}$ at block 1, $7\times10^{-8}$ at block 16 and $9\times10^{-7}$ at block 22, meaning the weights of the lower encoder blocks stay close to their pretrained values.

Training ran for 150 epochs of 250 optimizer steps, with 15 epochs of linear warmup followed by cosine decay to zero. Each optimizer step used a batch size of two and $160^3$ patches. The loss was the unweighted sum of a soft Dice loss and the cross-entropy loss. Training patches were sampled with a foreground oversampling probability of 0.33 and augmented with rotation ($p=0.2$, up to $30^\circ$ about each axis), scaling (factor 0.7--1.4), mirroring along each axis ($p=0.5$), Gaussian blurring, a multiplicative bias field, gamma transformation, motion ghosting, Gibbs ringing, simulated low resolution, and multiplicative and additive noise.

The model from the final epoch was evaluated; validation data were used only for monitoring. Full volumes were segmented by sliding-window inference with $160^3$ windows and an overlap of 50\%, summing the logits of overlapping windows with uniform weights and without test-time mirroring; predictions were mapped back to the native image space before evaluation. In the frozen-encoder experiments, the patch embedding, positional embedding, and all encoder blocks were fixed, and only SegDec and the fusion projections were trained; stochastic depth was disabled because a frozen encoder must be deterministic, and all other settings were unchanged.

\medskip
\noindent \textbf{Benchmarks}. We evaluated segmentation on 17 tasks built from nine public lesion segmentation datasets (Extended Data Fig.~\ref{extfig:evaluation}a,b): chronic stroke lesions in ATLAS v2.0~\cite{Liew2022} and R3.0~\cite{ATLAS3}, acute ischemic lesions in ISLES'22~\cite{Hernandez2022}, white matter hyperintensities in WMH 2017~\cite{Kuijf2019}, brain metastases in SBM~\cite{SBM, Grovik2019} and UCSF-BMSR~\cite{Rudie2024}, and post-treatment glioma in MU-Glioma-Post~\cite{MUGliomaPost, Mahmoud2025}, UCSD-PTGBM~\cite{UCSDPTGBM, Gagnon2026} and IvyGAP~\cite{IvyGAP, Puchalski2018}. Each task was evaluated in one of two data regimes. In the few-shot regime, models were trained on 20 cases. In the full-data regime, the cases of a dataset were split at the subject level into 40\% training, 10\% validation, and 50\% test, following the same percentage splits as in~\cite{Wald2025openmind}. In both regimes, in-distribution (ID) tasks were trained and tested on the same dataset, whereas out-of-distribution (OOD) tasks were trained on one dataset and tested on all cases of another. For WMH 2017, OOD performance was assessed across sites, training or testing on data from either Singapore or the Netherlands, respectively. Each segmentation task was run with four training splits that share one test set.

\subsection{Classification}\label{sec:methods-cls-probe}

Classification was evaluated with frozen encoders and a trained attentive probe, the protocol used to evaluate NeuroVFM~\cite{kondepudi2026health}. Since the MAE pretext task does not explicitly model clustering, its representations are not expected to be linearly separable, and the attentive probing results provide a more faithful assessment of representation quality than linear probing would. Token representations were extracted from four consecutive blocks $l^\star,\ldots,l^\star+3$, where $l^\star=\lfloor 2L/3\rfloor$, individually normalized with the encoder's final normalization layer, and averaged element-wise across blocks. This follows the observation that in masked image modeling the final encoder blocks partly take over the reconstruction task, so representation quality peaks at intermediate depth~\cite{alkin2025mimrefiner}. In line with this finding, combining representations
from intermediate blocks outperformed using representations from the final block alone.
For multi-sequence tasks, each sequence was encoded separately, and the token sets of all sequences were pooled together as one bag of $KN$ tokens $z_1,\dots,z_{KN}\in\mathbb{R}^{d}$. This fusion has no parameters, so only the probe was trained. The probe is a gated-attention multiple-instance pooler~\cite{Ilse2018} with one attention map per class $c$. The class logits are thus attention-weighted averages of per-token logits. Dropout ($p=0.5$) was applied to the tokens before both branches, and the probe has no normalization or residual connections.

\medskip
\noindent \textbf{Configuration}. The probe was trained with a binary cross-entropy loss on one-hot targets, with each class weighted by the ratio of negative to positive training cases, for 50 epochs with a batch size of 4, gradient clipping at a norm of 1.0 and AdamW ($\beta_1=0.9$, $\beta_2=0.98$, weight decay 0.05). Training inputs were augmented with rotation ($p=0.2$, up to $30^\circ$ about each axis), scaling ($p=0.2$, factor 0.7--1.4) and mirroring along each axis ($p=0.5$), applied identically to all sequences of a case. At training and test time, each sequence was z-score normalized and center-cropped or padded to $160^3$ voxels at its native resolution. The learning rate was warmed up linearly from $3\times10^{-4}$ to a peak of $1.5\times10^{-3}$ over the first 12.5\% of steps and then decayed with a cosine schedule towards $3\times10^{-6}$ over a horizon of 1.25 times the training length, as in the NeuroVFM implementation. The probe from the epoch with the highest validation AUROC was evaluated. The probe hyperparameters, the augmentation, and the readout depth were tuned on two tasks, AD/MCI/CN classification and cognitive impairment in MCSA, with the augmentation and readout depth additionally tuned on IDH status in UCSF-PDGM.

\medskip
\noindent \textbf{Benchmarks}. We evaluated classification on 13 tasks covering six clinical problems (Extended Data Fig.~\ref{extfig:evaluation}c,d): schizophrenia versus controls in COBRE~\cite{Aine2017, COBRE} and SRPBS Open~\cite{Tanaka2021}; autism spectrum disorder versus typical development in ABIDE-I~\cite{DiMartino2014}; cognitively normal versus mild cognitive impairment versus Alzheimer's disease in OASIS-4~\cite{Koenig2020}, I-ADNI~\cite{Cavedo2014}, WMH-AD~\cite{Tu2010}, VITA~\cite{Fischer2002}, EDSD~\cite{Brueggen2017} and MCSA~\cite{Roberts2008}; and isocitrate dehydrogenase (IDH) mutation and O\textsuperscript{6}-methylguanine-DNA methyltransferase (MGMT) promoter methylation status in UCSF-PDGM~\cite{UCSFPDGM, Calabrese2022} and
UPENN-GBM~\cite{UPENNGBM,Bakas2022}. For ID tasks, 50\% of the subjects of a dataset or pooled set of datasets were held out as a fixed test set, and the remaining subjects were divided into training (30\% of all subjects) and validation (20\%) sets in five random draws. For OOD tasks, the probe was trained on a source dataset, divided into 70\% training and 30\% validation in five random draws, and tested on all subjects of a target dataset: between SRPBS Open and COBRE in both directions, from EDSD to the pooled OASIS-4, I-ADNI, WMH-AD and VITA cohorts, from MCSA to EDSD, and from UCSF-PDGM to UPENN-GBM for IDH and MGMT status.

\subsection{Evaluation metrics}\label{sec:methods-metrics}

For segmentation, with $\mathrm{TP}$, $\mathrm{FP}$ and $\mathrm{FN}$ the true-positive, false-positive and false-negative voxels of a class in a test case, we report the Dice similarity coefficient, $\mathrm{DSC}=2\mathrm{TP}/(2\mathrm{TP}+\mathrm{FP}+\mathrm{FN})$, and volumetric similarity, $\mathrm{VS}=1-\lvert\mathrm{FN}-\mathrm{FP}\rvert/(2\mathrm{TP}+\mathrm{FP}+\mathrm{FN})$, computed in the native image space. A case in which both prediction and reference are empty for a class was excluded for that class; a case in which only one of them is empty scores zero. Scores were averaged over test cases for each foreground class and then over classes. For the glioma tasks, the classes were the whole tumor, tumor core, and enhancing tumor regions. For classification, we report the area under the receiver operating characteristic curve (AUROC), the area under the precision--recall curve (AUPRC, computed as average precision) and the F1 score. All three were computed one-versus-rest for each class from that class's logit and macro-averaged over classes, including both classes of binary tasks; for the F1 score, each class was predicted positive if its logit was positive. AUROC was the primary metric. Results are reported as mean over training splits (four for segmentation, five for classification).

\subsection{Baselines}\label{sec:methods-baselines}

We compared \method with three groups of methods:
(1) Published foundation models, each with its own pretraining data, architecture, and training recipe: the convolutional and transformer nnFoundation models~\cite{harsy2026nnfoundation}, NeuroVFM~\cite{kondepudi2026health}, BrainIAC~\cite{tak2026generalizable}, MARS~\cite{Qiu2026} and BrainSegFounder~\cite{Cox2024}. (2) Self-supervised baselines from the OpenMind benchmark~\cite{Wald2025openmind}, which share pretraining data and architectures and therefore isolate the effect of the pretraining objective: MAE~\cite{He2022}, SimCLR~\cite{Chen2020}, VoCo~\cite{Wu2024} and VolumeFusion~\cite{Wang2023}, each with both ResEnc-L and Primus-M encoders. (3) As a supervised baseline, nnU-Net~\cite{Isensee2021} was trained from scratch.

\subsection{Hardware and software}\label{sec:methods-hardware}

Pretraining was run on the Gefion supercomputer (Danish Centre for AI Innovation) on nodes with eight NVIDIA H100 80\,GB GPUs each, using two nodes for \method-B and -L and four nodes for \method-H and -G. Fine-tuning and probing were run on the MeluXina supercomputer (EuroHPC) on NVIDIA A100 40\,GB GPUs, with one GPU per run. All models were implemented in Python (3.11.3 for pretraining, 3.13.1 for fine-tuning and probing) with PyTorch 2.6.0~\cite{paszke2019pytorch}, PyTorch Lightning 2.4.0, Hydra (1.3.2 and 1.3.4), timm 1.0.14 and NumPy (2.4.4 and 2.5.1); Training used bfloat16 mixed precision and distributed data parallelism. Fine-tuning used gradient checkpointing for the four-sequence tasks of \method-g.

\begin{extfigure}
    \centering
    \includegraphics[width=\linewidth]{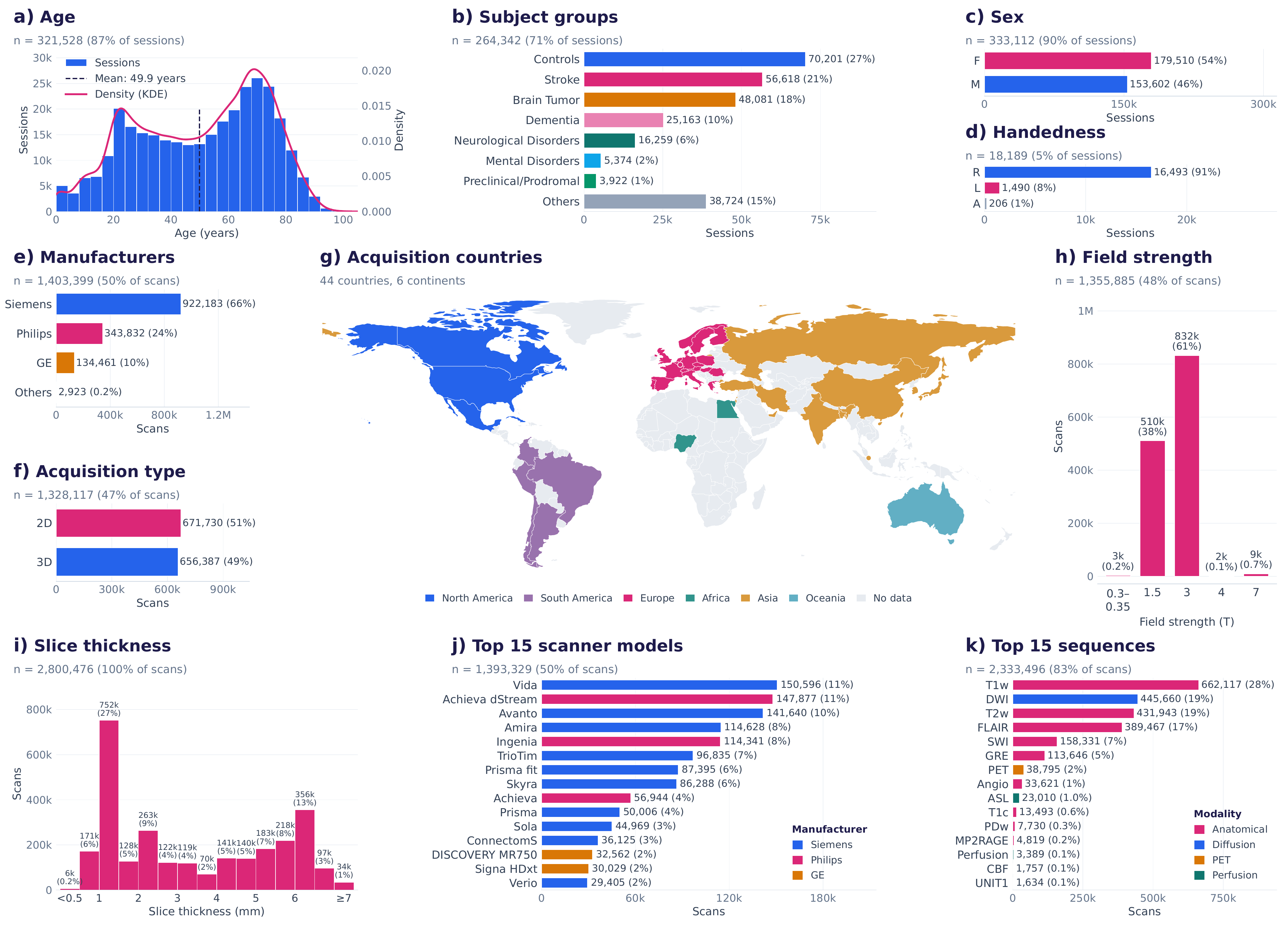}
    \caption{\textbf{Overview of the FOMO3M pretraining corpus.}
             \textbf{a}, Age at scan session, with kernel density estimate (KDE) and mean.
             \textbf{b}, Subject groups.
             \textbf{c}, Sex.
             \textbf{d}, Handedness (R, right; L, left; A, ambidextrous).
             \textbf{e}, Scanner manufacturer.
             \textbf{f}, Acquisition type (2D or 3D).
             \textbf{g}, Countries in which at least one scan was acquired.
             \textbf{h}, Magnetic field strength; field strengths with fewer than 300 scans are not shown.
             \textbf{i}, Slice thickness. Values are read from image headers and may reflect resampling applied in the source dataset.
             \textbf{j}, The 15 most frequent scanner models, coloured by manufacturer.
             \textbf{k}, The 15 most frequent sequence types, coloured by image modality.
             Panels \textbf{a}--\textbf{d} are counted per session and panels \textbf{e}, \textbf{f} and \textbf{h}--\textbf{k} per scan. Each panel includes only the sessions or scans for which that variable was recorded; panel titles give this number ($n$) and its share of the corpus, and bar percentages are calculated out of $n$. Individual dataset overviews are given in Extended Data Fig.~\ref{extfig:FOMO3Mdatasets}. More information about FOMO3M is provided in the Method section.}
    \label{extfig:fomo3m}
\end{extfigure}

\begin{extfigure}
    \centering
    \includegraphics[width=\linewidth]{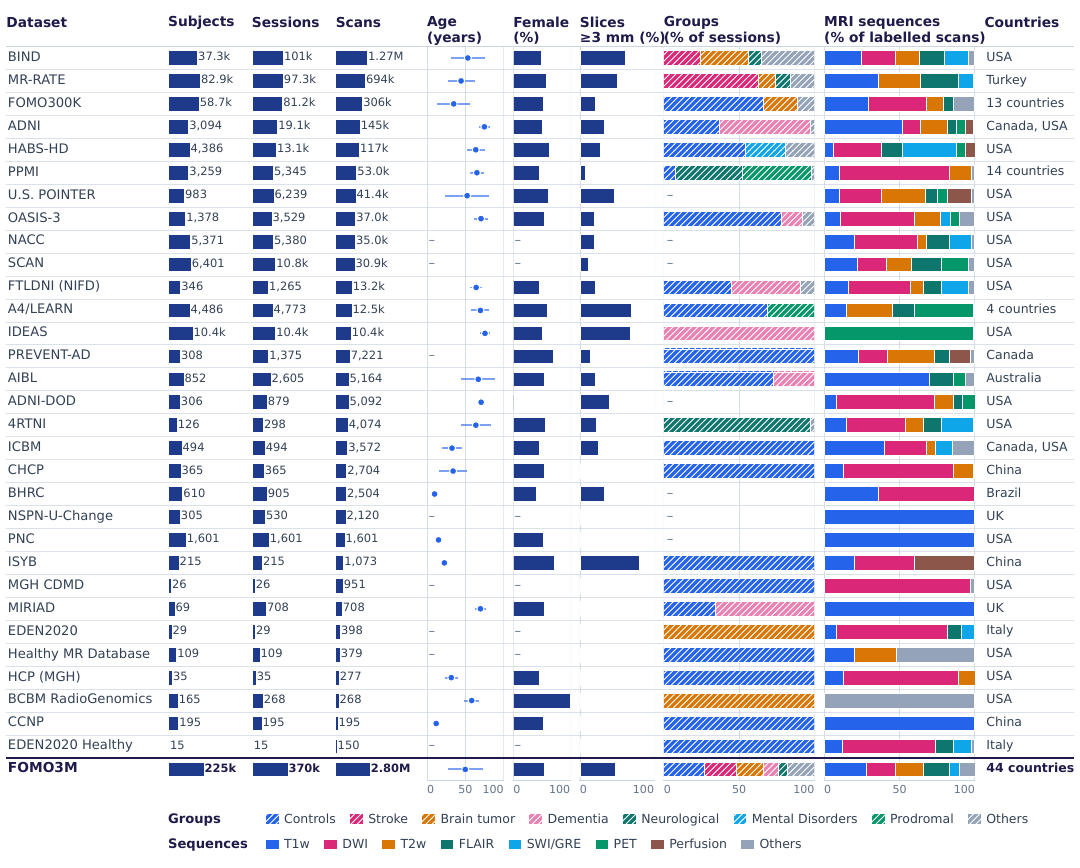}
    \caption{\textbf{Composition of FOMO3M by source dataset.} Subjects, sessions, and scans are shown on a logarithmic scale (k, thousands; M, millions). Age shows the mean (dot) $\pm$ one standard deviation (line) over sessions, and female (\%) is computed over subjects. Slices $\geq$3\,mm gives the percentage of scans with a slice thickness of at least 3\,mm. Groups show the share of sessions in each category reported by the source dataset. Sessions with several reported groups are assigned to a single category (brain tumor $>$ stroke $>$ dementia $>$ neurological $>$ psychiatric $>$ prodromal $>$ controls). Controls include participants without a reported neurological or psychiatric condition. MRI sequences show the share of scans with a sequence label, with SWI and GRE combined, and ASL, CBF, and M0 shown as perfusion. In both ``Groups'' and ``MRI sequences'' columns, categories below 5\% of a dataset and source-specific labels are shown as Others (grey). A dash indicates that the information is not available for that dataset. }
    \label{extfig:FOMO3Mdatasets}
\end{extfigure}

\begin{extfigure}
    \centering
    \includegraphics[width=.96\linewidth]{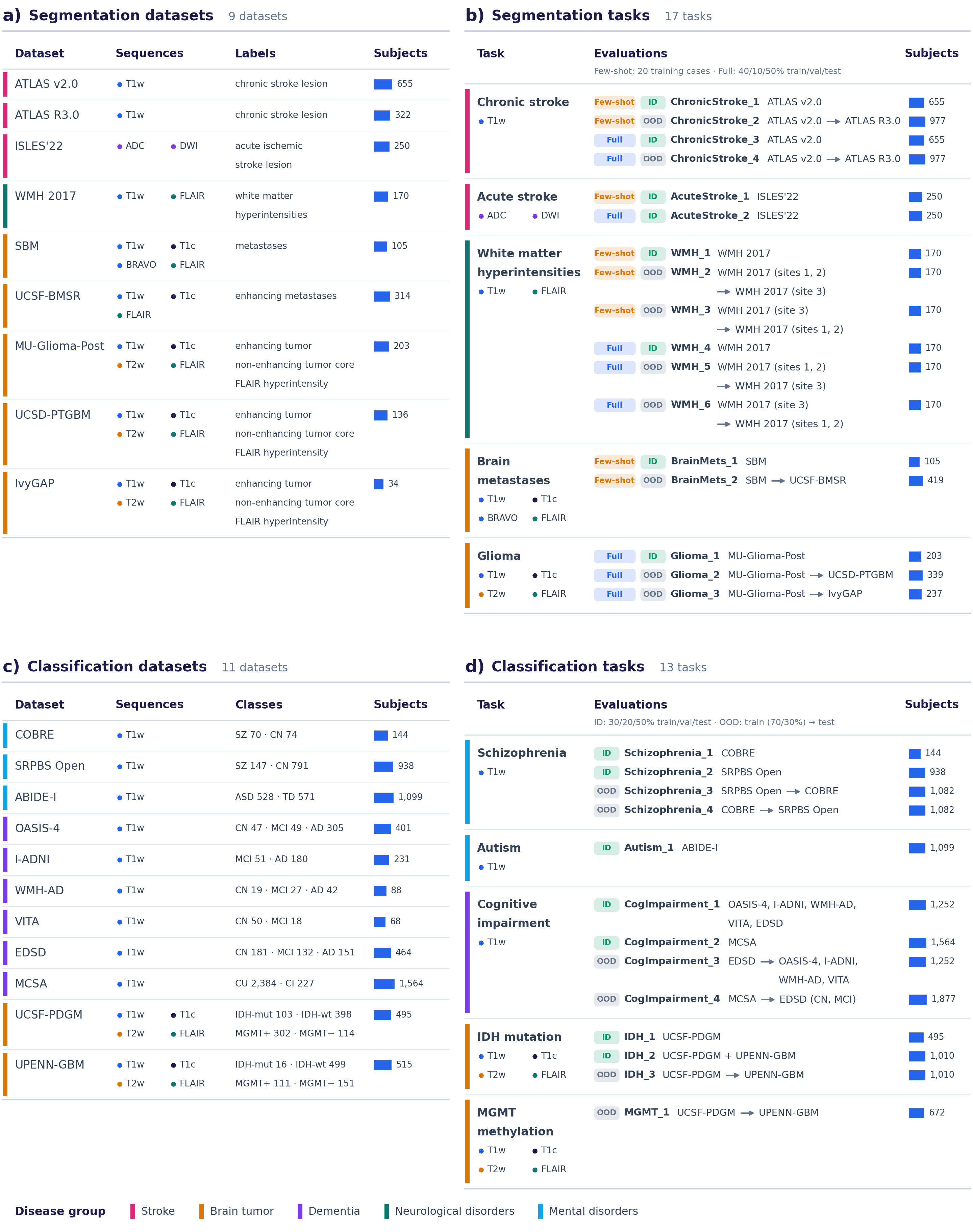}
    \caption{\textbf{Downstream evaluation benchmark.} \method was evaluated on 30 tasks built from 20 public datasets: 17 segmentation tasks (top) and 13 classification tasks (bottom). \textbf{a},~\textbf{c}, Segmentation (\textbf{a}) and classification (\textbf{c}) datasets, with the MRI sequences used, the segmented labels or the number of cases per class, and the number of subjects (log scale). \textbf{b},~\textbf{d}, Segmentation (\textbf{b}) and classification (\textbf{d}) tasks, grouped by clinical problem. Each task is tagged as in-distribution (ID), trained and tested on the same dataset, or out-of-distribution (OOD), trained on a source dataset and tested on a different target dataset or site (arrow), and, for segmentation, as trained on 20 cases (few-shot) or on the full training set (full). For OOD tasks, the number of subjects includes both source and target. Bar colours indicate the disease group. Class counts are per scan for datasets with several scans per subject (MCSA, UCSF-PDGM). Splits and preprocessing are described in \hyperref[sec:methods]{Methods}. T1c, post-contrast T1-weighted; BRAVO, 3D T1-weighted inversion-recovery gradient echo; CN, cognitively normal; MCI, mild cognitive impairment; AD, Alzheimer's disease; CU, cognitively unimpaired; CI, cognitively impaired; SZ, schizophrenia; ASD, autism spectrum disorder; TD, typical development; MGMT+/-, methylated/unmethylated MGMT promoter; WMH, white matter hyperintensities.}
    \label{extfig:evaluation}
\end{extfigure}

\begin{extfigure}
    \centering
    \includegraphics[width=\linewidth]{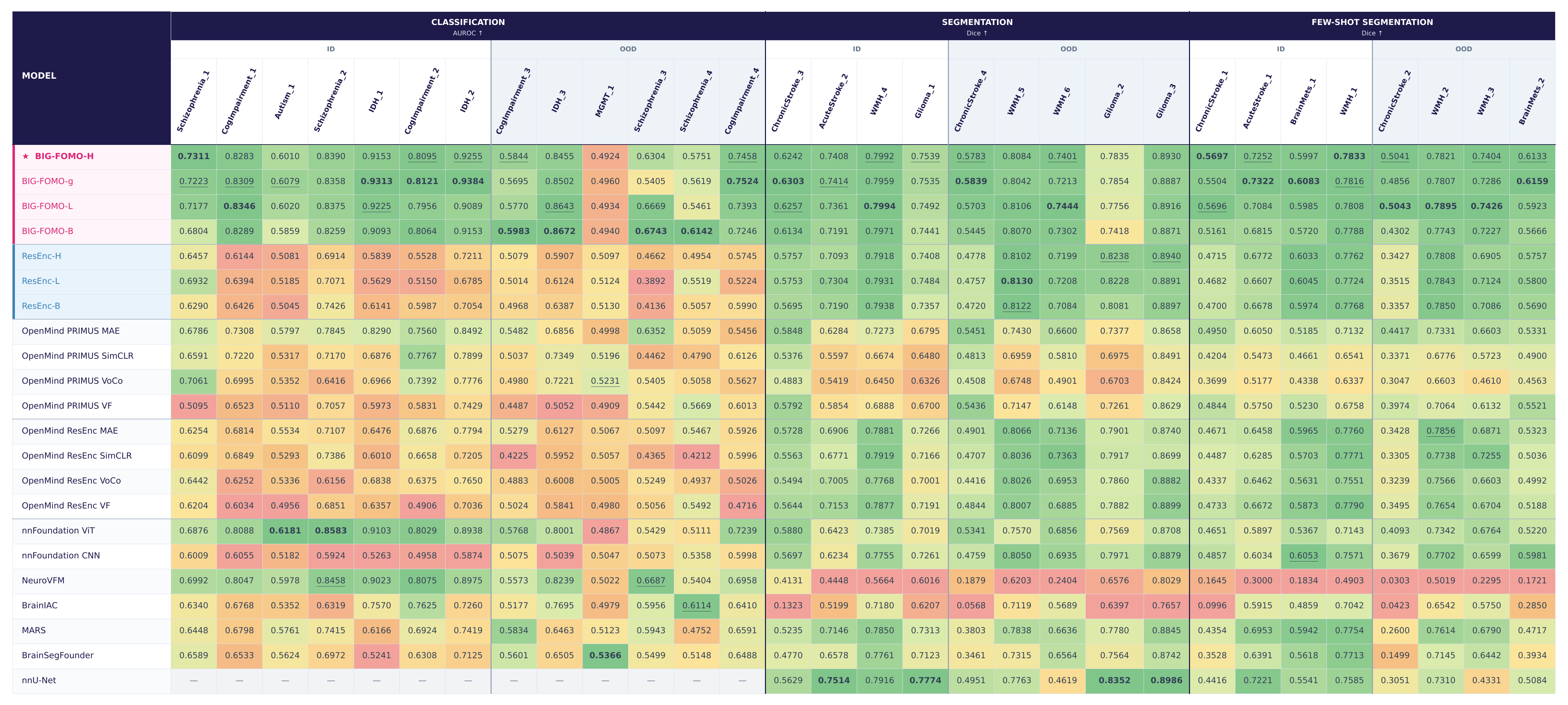}
    \caption{\textbf{Task-level classification and segmentation performance.}
    Performance of 22 model variants across 30 task evaluations: 13 classification, nine full-training segmentation and eight few-shot segmentation evaluations, including in-distribution (ID) and out-of-distribution (OOD) settings. Values are AUROC for classification and Dice for segmentation. Cell colours are scaled independently within each task column, from red (worst) through yellow to green (best). Bold and underlined values indicate the best and second-best distinct scores, respectively. Grey cells with dashes indicate unavailable results for the segmentation-only nnU-Net baseline.}
    \label{extfig:all-results-table}
\end{extfigure}

\begin{extfigure}
    \centering
    \includegraphics[width=.7\linewidth]{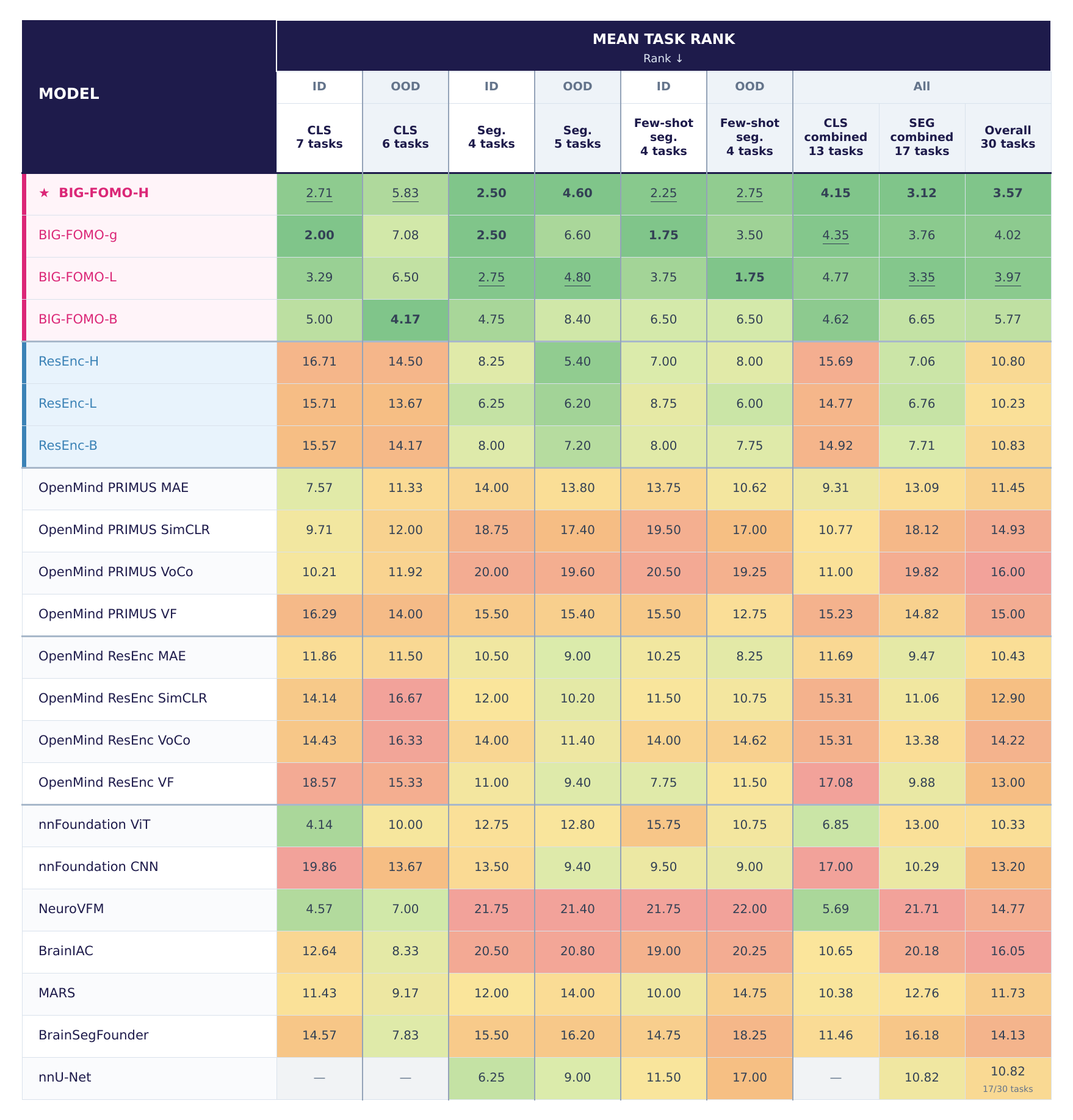}
    \caption{\textbf{Mean task ranks across benchmark categories.}
Models are ranked separately within each task using available scores, with rank 1 indicating the best performance and exact ties receiving average ranks. Category columns report mean task ranks; Overall averages individual task ranks with equal weight per available task. Missing results are excluded, and partial coverage is indicated as $n/N$ tasks. nnU-Net's overall rank includes only segmentation evaluations and is not directly comparable. Cell colours are scaled independently within each column, from green (lowest rank) through yellow to red (highest rank). Bold and underlined values indicate the best and second-best distinct mean ranks, respectively.}
    \label{extfig:rank-summary}
\end{extfigure}

\begin{extfigure}
    \centering
    \includegraphics[width=\linewidth]{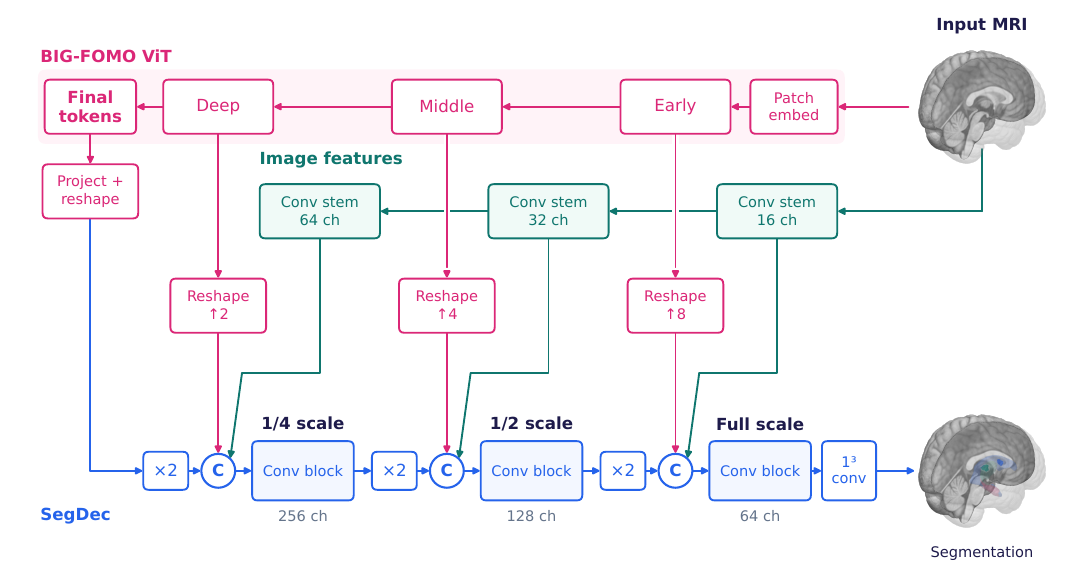}
    \caption{\textbf{SegDec segmentation decoder architecture for BIG-FOMO.} Final transformer tokens are projected and reshaped to initialize a convolutional decoder. At each decoding stage, the upsampled decoder representation is concatenated with both an independently upsampled intermediate transformer feature and a scale-matched convolutional feature derived from the input MRI. This three-way fusion incorporates image-level features throughout decoding. Convolution blocks comprise a \(3\times3\times3\) convolution, instance normalization and LeakyReLU. A final \(1\times1\times1\) convolution produces full-resolution segmentation logits. C denotes channel concatenation, \(\uparrow\) indicates the total skip-upsampling factor, and \(\times 2\) denotes stride-2 transposed convolution.}
    \label{extfig:segdec}
\end{extfigure}

\section*{Data availability}
\label{sec:data_availability}
All datasets used for pretraining (FOMO3M) and evaluation are available from their original sources, as listed in Extended Data Figs.~\ref{extfig:FOMO3Mdatasets} and~\ref{extfig:evaluation}, respectively. We document how to reproduce FOMO3M at \url{https://huggingface.co/datasets/FOMO-MRI/FOMO3M}, and provide code to preprocess each dataset in the \texttt{asparagus preprocessing} repository (\url{https://github.com/sllambias/asparagus_preprocessing}).

\section*{Code availability}
\label{sec:code_availability}
The code used for pretraining, fine-tuning and evaluation is publicly available at \url{https://github.com/sllambias/asparagus}. All pretrained \method checkpoints (\method-B, -L, -H and -g) are available on Hugging Face at \url{https://huggingface.co/collections/FOMO-MRI/big-fomo}.

\begingroup
\renewcommand{\bibsection}{
\endgroup

\backmatter

\bmhead{Funding}
Asbjørn Munk has received funding from the Danish Data Science Academy, which is funded by the Novo Nordisk Foundation (NNF21SA0069429) and Villum Fonden (40516).
Stefano Cerri has received funding from the Lundbeck Foundation (R449-2023-1512).
Jakob Ambsdorf has received funding from the DIREC project FairFM (U02).

Computational resources were provided by the Danish Centre for AI Innovation through the Gefion AI supercomputer, funded by the Novo Nordisk Foundation (grant number 0104988), and by the European High Performance Computing Joint Undertaking (EuroHPC JU) through access to the MeluXina supercomputer under the AI Factory for Science and Collaborative EU Projects call (project EHPC-AIF-2026SC01-054).

\clearpage
\begin{appendices}

\phantomsection\label{sec:consortia}
\section*{Consortia}

Part of the FOMO3M pretraining corpus and of the evaluation datasets was obtained from the following studies. The wording below follows the data
use requirements of each study.

\medskip

\dataset{The Health and Aging Brain Study (HABS-HD) Study Team} MPIs: Sid E O'Bryant, Kristine Yaffe,
    Arthur Toga, Robert Rissman, \& Leigh Johnson; and the HABS-HD
    Investigators: Meredith Braskie, Kevin King, James R Hall, Melissa
    Petersen, Raymond Palmer, Robert Barber, Yonggang Shi, Fan Zhang, Rajesh
    Nandy, Roderick McColl, David Mason, Bradley Christian, Nicole Phillips,
    Stephanie Large, Joe Lee, Badri Vardarajan, Monica Rivera Mindt, Amrita
    Cheema, Lisa Barnes, Mark Mapstone, Annie Cohen, Amy Kind, Ozioma
    Okonkwo, Raul Vintimilla, Zhengyang Zhou, Michael Donohue, Rema Raman,
    Matthew Borzage, Michelle Mielke, Beau Ances, Ganesh Babulal, Jorge
    Llibre-Guerra, Carl Hill and Rocky Vig.

\medskip

\dataset{The Alzheimer's Disease Neuroimaging Initiative (ADNI)} Data used in preparation of this article were obtained from the Alzheimer's Disease Neuroimaging Initiative (ADNI) database (\url{adni.loni.usc.edu}). As such, the investigators within the ADNI contributed to the design and implementation of ADNI and/or provided data but did not participate in analysis or writing of this report. A complete listing of ADNI investigators can be found at: \url{http://adni.loni.usc.edu/wp-content/uploads/how_to_apply/ADNI_Acknowledgement_List.pdf}

\medskip

\dataset{The Australian Imaging Biomarkers and Lifestyle flagship study of ageing (AIBL)} Data used in the preparation of this article was obtained from the Australian Imaging Biomarkers and Lifestyle flagship study of ageing (AIBL) funded by the Commonwealth Scientific and Industrial Research Organisation (CSIRO) which was made available at the ADNI database (\url{www.loni.usc.edu/ADNI}). The AIBL researchers contributed data but did not participate in analysis or writing of this report. AIBL researchers are listed at \url{data.aibl.org.au/adni/}.

\medskip

\dataset{The U.S. POINTER Neuroimaging Ancillary Study and the U.S. POINTER Study (U.S. POINTER)} Some data used in preparation of this article were obtained from the U.S. study to PrOtect brain health through lifestyle INTErvention to Reduce risk (U.S. POINTER) database.

\medskip

\dataset{The 4-Repeat Tauopathy Neuroimaging Initiative (4RTNI)} Data used in preparation of this article were obtained from the 4-Repeat Tauopathy Neuroimaging Initiative (4RTNI) database (\url{http://4rtni-ftldni.ini.usc.edu}). The investigators at 4RTNI contributed to the design and implementation of 4RTNI and/or provided data, but did not participate in analysis or writing of this report.

\medskip

\dataset{The Frontotemporal Lobar Degeneration Neuroimaging Initiative (FTLDNI)} Data used in preparation of this article were obtained from the Frontotemporal Lobar Degeneration Neuroimaging Initiative (FTLDNI) database. The investigators at NIFD/FTLDNI contributed to the design and implementation of FTLDNI and/or provided data, but did not participate in analysis or writing of this report (unless otherwise listed). The FTLDNI investigators included the following individuals: Howard Rosen (University of California, San Francisco; PI); Bradford C. Dickerson (Harvard Medical School and Massachusetts General Hospital); Kimiko Domoto-Reilly (University of Washington School of Medicine); David Knopman (Mayo Clinic, Rochester); Bradley F. Boeve (Mayo Clinic, Rochester); Adam L. Boxer, John Kornak, Bruce L. Miller, William W. Seeley, Maria-Luisa Gorno-Tempini, Scott McGinnis and Maria Luisa Mandelli (University of California, San Francisco).

\medskip

\dataset{The Mayo Clinic Study of Aging (MCSA)} Data used in preparation of this article were shared by the Mayo Clinic Study of Aging (MCSA) (\url{https://www.mayo.edu/research/centers-programs/alzheimers-disease-research-center/research-activities/mayo-clinic-study-aging/overview}). The investigators and staff of the MCSA contributed to producing the shared data, but they did not participate in this study's design, its analyses, or the writing of this publication. The MCSA ensures only the scientific integrity of the data that it shared, but they did not review this publication and not responsible for its content.

\medskip

\dataset{The neuGRID Investigators} Data used in preparation of this article were obtained from the neuGRID platform (\url{https://neugrid2.eu}). As such, the neuGRID researchers contributed to the design and implementation of the data and/or provided data but did not participate in analysis or writing of this work. The complete listing of neuGRID researchers for acknowledgment is provided hereinafter: Damiano Archetti1, Silvia De Francesco1, Claudio Crema1, Cesare M. Baronio1, Alberto Boccali1, Alberto Redolfi1 (PI). (1) Neuroinformatics lab, IRCCS Centro San Giovanni di Dio Fatebenefratelli, Brescia, Italy.

\section{Dataset Acknowledgments}

\dataset{FOMO300K} BraTS-GEN: Data used in this publication were obtained as part of the Challenge project through Synapse ID (syn53708249). Beijing Enhanced: Financial support for the data used in this project was provided by a grant from the National Natural Science Foundation of China: 30770594 and a grant from the National High Technology Program of China (863): 2008AA02Z405. OASIS1: Data were provided in part by OASIS-1: Cross-Sectional: Principal Investigators: D. Marcus, R, Buckner, J, Csernansky J. Morris; P50 AG05681, P01 AG03991, P01 AG026276, R01 AG021910, P20 MH071616, U24 RR021382. OASIS2: Data were provided in part by OASIS-2: Longitudinal: Principal Investigators: D. Marcus, R, Buckner, J. Csernansky, J. Morris; P50 AG05681, P01 AG03991, P01 AG026276, R01 AG021910, P20 MH071616, U24 RR021382. HCP Wu Minn Test Retest: Data were provided in part by the Human Connectome Project, WU-Minn Consortium (Principal Investigators: David Van Essen and Kamil Ugurbil; 1U54MH091657) funded by the 16 NIH Institutes and Centers that support the NIH Blueprint for Neuroscience Research; and by the McDonnell Center for Systems Neuroscience at Washington University. HCP Wu Minn: Data were provided in part by the Human Connectome Project, WU-Minn Consortium (Principal Investigators: David Van Essen and Kamil Ugurbil; 1U54MH091657) funded by the 16 NIH Institutes and Centers that support the NIH Blueprint for Neuroscience Research; and by the McDonnell Center for Systems Neuroscience at Washington University. GSP: Data were provided in part by the Brain Genomics Superstruct Project of Harvard University and the Massachusetts General Hospital, (Principal Investigators: Randy Buckner, Joshua Roffman, and Jordan Smoller), with support from the Center for Brain Science Neuroinformatics Research Group, the Athinoula A. Martinos Center for Biomedical Imaging, and the Center for Human Genetic Research. 20 individual investigators at Harvard and MGH generously contributed data to the overall project.

\medskip

\dataset{OASIS-3} Data were provided in part by OASIS-3: Longitudinal Multimodal Neuroimaging: Principal Investigators: T. Benzinger, D. Marcus, J. Morris; NIH P30 AG066444, P50 AG00561, P30 NS09857781, P01 AG026276, P01 AG003991, R01 AG043434, UL1 TR000448, R01 EB009352, P30 AG066444, AW00006993. AV-45 doses were provided by Avid Radiopharmaceuticals, a wholly owned subsidiary of Eli Lilly. AV-1451 doses were provided by Avid Radiopharmaceuticals, a wholly owned subsidiary of Eli Lilly.

\medskip

\dataset{A4/LEARN} The A4 Study is a secondary prevention trial in preclinical Alzheimer's disease, aiming to slow cognitive decline associated with brain amyloid accumulation in clinically normal older individuals. The A4 Study is funded by a public-private-philanthropic partnership, including funding from the National Institutes of Health-National Institute on Aging, Eli Lilly and Company, Alzheimer's Association, Accelerating Medicines Partnership, GHR Foundation, an anonymous foundation and additional private donors, with in-kind support from Avid and Cogstate. The companion observational Longitudinal Evaluation of Amyloid Risk and Neurodegeneration (LEARN) Study is funded by the Alzheimer's Association and GHR Foundation. The A4 and LEARN Studies are led by Dr. Reisa Sperling at Brigham and Women's Hospital, Harvard Medical School and Dr. Paul Aisen at the Alzheimer's Therapeutic Research Institute (ATRI), University of Southern California. The A4 and LEARN Studies are coordinated by ATRI at the University of Southern California, and the data are made available through the Laboratory for Neuro Imaging at the University of Southern California. The participants screening for the A4 Study provided permission to share their de-identified data in order to advance the quest to find a successful treatment for Alzheimer's disease. We would like to acknowledge the dedication of all the participants, the site personnel, and all of the partnership team members who continue to make the A4 and LEARN Studies possible. The complete A4 Study Team list is available on: \url{www.actcinfo.org/a4-study-team-lists}.

\medskip

\dataset{HABS-HD} Research reported on this publication was supported by the National Institute on Aging of the National Institutes of Health under Award Numbers R01AG054073, R01AG058533, R01AG070862, P41EB015922 and U19AG078109. The content is solely the responsibility of the authors and does not necessarily represent the official views of the National Institutes of Health.

\medskip

\dataset{ADNI} Data collection and sharing for the Alzheimer's Disease Neuroimaging Initiative (ADNI) is funded by the National Institute on Aging (National Institutes of Health Grant U19AG024904). The grantee organization is the Northern California Institute for Research and Education. In the past, ADNI has also received funding from the National Institute of Biomedical Imaging and Bioengineering, the Canadian Institutes of Health Research, and private sector contributions through the Foundation for the National Institutes of Health (FNIH) including generous contributions from the following: AbbVie, Alzheimer's Association; Alzheimer's Drug Discovery Foundation; Araclon Biotech; BioClinica, Inc.; Biogen; Bristol-Myers Squibb Company; CereSpir, Inc.; Cogstate; Eisai Inc.; Elan Pharmaceuticals, Inc.; Eli Lilly and Company; EuroImmun; F. Hoffmann-La Roche Ltd and its affiliated company Genentech, Inc.; Fujirebio; GE Healthcare; IXICO Ltd.; Janssen Alzheimer Immunotherapy Research \& Development, LLC.; Johnson \& Johnson Pharmaceutical Research \& Development LLC.; Lumosity; Lundbeck; Merck \& Co., Inc.; Meso Scale Diagnostics, LLC.; NeuroRx Research; Neurotrack Technologies; Novartis Pharmaceuticals Corporation; Pfizer Inc.; Piramal Imaging; Servier; Takeda Pharmaceutical Company; and Transition Therapeutics.

\medskip

\dataset{IDEAS} Imaging Dementia - Evidence for Amyloid Scanning (IDEAS) study (NCT\# 02420756) evaluated the clinical utility of amyloid PET in Medicare beneficiaries with MCI or dementia meeting Appropriate Use Criteria for amyloid PET. The IDEAS study was funded by the Alzheimer's Association, the American College of Radiology, Avid Radiopharmaceuticals Inc (a wholly owned subsidiary of Eli Lilly and Company), General Electric Healthcare, and Life Molecular Imaging (formerly Piramal Imaging). The Centers for Medicare \& Medicaid Services provided coverage for amyloid PET scans under coverage with evidence development.

\medskip

\dataset{FTLDNI (NIFD)} Data collection and sharing for this project was funded by the Frontotemporal Lobar Degeneration Neuroimaging Initiative (National Institutes of Health Grant R01 AG032306). The study is coordinated through the University of California, San Francisco, Memory and Aging Center. FTLDNI data are disseminated by the Laboratory for Neuro Imaging at the University of Southern California.

\medskip

\dataset{CHCP} Data were provided in part by the Chinese Human Connectome Project (CHCP, PI: Jia-Hong Gao) funded by the Beijing Municipal Science \& Technology Commission, Chinese Institute for Brain Research (Beijing), National Natural Science Foundation of China, and the Ministry of Science and Technology of China.

\medskip

\dataset{ICBM} Data collection and sharing for this project was provided by the International Consortium for Brain Mapping (ICBM; Principal Investigator: John Mazziotta, MD, PhD). ICBM funding was provided by the National Institute of Biomedical Imaging and BioEngineering. ICBM data are disseminated by the Laboratory of Neuro Imaging at the University of Southern California. Data used in the preparation of this work were obtained from the International Consortium for Brain Mapping (ICBM) database (\url{www.loni.usc.edu/ICBM}). The ICBM project (Principal Investigator John Mazziotta, M.D., University of California, Los Angeles) is supported by the National Institute of Biomedical Imaging and BioEngineering. ICBM is the result of efforts of co-investigators from UCLA, Montreal Neurologic Institute, University of Texas at San Antonio, and the Institute of Medicine, Juelich/Heinrich Heine University - Germany.

\medskip

\dataset{ADNI-DOD} Data collection and sharing for this project was funded by the Alzheimer's Disease Neuroimaging Initiative (ADNI) (National Institutes of Health Grant U01 AG024904) and DOD ADNI (Department of Defense award number W81XWH-12-2-0012). ADNI is funded by the National Institute on Aging, the National Institute of Biomedical Imaging and Bioengineering, and through generous contributions from the following: Alzheimer's Association; Alzheimer's Drug Discovery Foundation; BioClinica, Inc.; Biogen Idec Inc.; Bristol-Myers Squibb Company; Eisai Inc.; Elan Pharmaceuticals, Inc.; Eli Lilly and Company; F. Hoffmann-La Roche Ltd and its affiliated company Genentech, Inc.; GE Healthcare; Innogenetics, N.V.; IXICO Ltd.; Janssen Alzheimer Immunotherapy Research \& Development, LLC.; Johnson \& Johnson Pharmaceutical Research \& Development LLC.; Medpace, Inc.; Merck \& Co., Inc.; Meso Scale Diagnostics, LLC.; NeuroRx Research; Novartis Pharmaceuticals Corporation; Pfizer Inc.; Piramal Imaging; Servier; Synarc Inc.; and Takeda Pharmaceutical Company. The Canadian Institutes of Health Research is providing funds to support ADNI clinical sites in Canada. Private sector contributions are facilitated by the Foundation for the National Institutes of Health (\url{www.fnih.org}). The grantee organization is the Northern California Institute for Research and Education, and the study is coordinated by the Alzheimer's Disease Cooperative Study at the University of California, San Diego. ADNI data are disseminated by the Laboratory for Neuro Imaging at the University of Southern California. This research was also supported by NIH grants P30 AG010129 and K01 AG030514.

\medskip

\dataset{PPMI} Data used in the preparation of this article was obtained on 2025-04-25 from the Parkinson's Progression Markers Initiative (PPMI) database (\url{www.ppmi-info.org/access-data-specimens/download-data}),
RRID:SCR\_006431. For up-to-date information on the study, visit \url{www.ppmi-info.org}. PPMI -- a public-private partnership -- is funded by the Michael J. Fox Foundation for Parkinson's Research, and funding partners; including AbbVie, Alamar Biosciences, Aligning Science Across Parkinson’s (ASAP), Arrowhead Pharma, Arvinas, AskBio, BIAL, BioArctic, Biohaven, BlueRock Therapeutics, Bristol Myers Squibb, Calico Labs, Capsida Biotherapeutics, Critical Path Institute, DaCapo Brainscience, Denali, Edmond J. Safra Foundation, Eli Lilly, Gain Therapeutics, GE Healthcare, Genentech, GSK, Insitro, Johnson \& Johnson Innovative Medicine, Lundbeck, Merck, Neumora, Neuron23, Novartis, Olink, Regeneron, Roche, Sanofi, Tenvie, UCB, Vanqua Bio, Voyager Therapeutics, The Weston Family Foundation.

\medskip

\dataset{4RTNI} Data collection and sharing for this project was funded by the 4-Repeat Tauopathy Neuroimaging Initiative (4RTNI) (National Institutes of Health Grant R01 AG038791) and through generous contributions from the Tau Research Consortium. The study is coordinated through the University of California, San Francisco, Memory and Aging Center. 4RTNI data are disseminated by the Laboratory for Neuro Imaging at the University of Southern California.

\medskip

\dataset{AIBL} Data used in the preparation of this article was obtained from the Australian Imaging Biomarkers and Lifestyle flagship study of ageing (AIBL). See \url{data.aibl.org.au/adni/} for further details.

\medskip

\dataset{MIRIAD} Data used in the preparation of this article were obtained from the MIRIAD database. The MIRIAD investigators did not participate in analysis or writing of this report. The MIRIAD dataset is made available through the support of the UK Alzheimer’s Society (Grant RF116). The original data collection was funded through an unrestricted educational grant from GlaxoSmithKline (Grant 6GKC).

\medskip

\dataset{PREVENT-AD} Data used in preparation of this article were obtained from the Pre-symptomatic Evaluation of Novel or Experimental Treatments for Alzheimer's Disease (PREVENT-AD) program \citep{Breitner2016}.

\medskip

\dataset{NSPN-U-Change} Data collection and sharing for this project was provided by the NeuroScience in Psychiatry Network funded through a strategic award from the Wellcome Trust to the University of Cambridge and University College London (095844/Z/11/Z). Additional support was provided by the National Institute for Health (NIHR) Applied Research Collaboration East of England and the NIHR Cambridge Biomedical Research Centre.

\medskip

\dataset{HCP (MGH)} Data collection and sharing for this project was provided by the Human Connectome Project (HCP; Principal Investigators: Bruce Rosen, M.D., Ph.D., Arthur W. Toga, Ph.D., Van J. Weeden, MD). HCP funding was provided by the National Institute of Dental and Craniofacial Research (NIDCR), the National Institute of Mental Health (NIMH), and the National Institute of Neurological Disorders and Stroke (NINDS). HCP data are disseminated by the Laboratory of Neuro Imaging at the University of Southern California.

\medskip

\dataset{NACC} The NACC database is funded by NIA/NIH Grant U24 AG072122. NACC data are contributed by the NIA-funded ADRCs: P30 AG062429 (PI James Brewer, MD, PhD), P30 AG066468 (PI Oscar Lopez, MD), P30 AG062421 (PI Teresa Gomez-Isla, MD), P30 AG066509 (PI Thomas Grabowski, MD), P30 AG066514 (PI Mary Sano, PhD), P30 AG066530 (PI Helena Chui, MD, Arthur Toga, PhD), P30 AG066507 (PI Marilyn Albert, PhD), P30 AG066444 (PI David Holtzman, MD), P30 AG066518 (PIs Lisa Silbert, MD, Kevin Duff, PhD), P30 AG066512 (PI Thomas Wisniewski, MD), P30 AG066462 (PI Scott Small, MD), P30 AG072979 (PI David Wolk, MD), P30 AG072972 (PIs Charles DeCarli, MD, Rachel Whitmer, PhD), P30 AG072976 (PI Andrew Saykin, PsyD), P30 AG072975 (PI Julie Schneider, MD, MS), P30 AG072978 (PI Ann McKee, MD), P30 AG072977 (PI Robert Vassar, PhD), P30 AG066519 (PI Joshua Grill, PhD), P30 AG062677 (PIs Brad Boeve, MD, Ronald Petersen, MD, PhD), P30 AG079280 (PI Jessica Langbaum, PhD), P30 AG062422 (PI Gil Rabinovici, MD), P30 AG066511 (PI Allan Levey, MD, PhD), P30 AG072946 (PI Linda Van Eldik, PhD), P30 AG062715 (PI Sanjay Asthana, MD, FRCP), P30 AG072973 (PI Russell Swerdlow, MD), P30 AG066506 (PIs Glenn Smith, PhD, ABPP, David Lowenstein, PhD, Ranjan Duara, MD), P30 AG066508 (PIs Stephen Strittmatter, MD, PhD, Christopher Van Dyck, MD), P30 AG066515 (PI Victor Henderson, MD, MS), P30 AG072947 (PI Suzanne Craft, PhD), P30 AG072931 (PI Henry Paulson, MD, PhD), P30 AG066546 (PIs Sudha Seshadri, MD, Gladys Maestre, MD, PhD), P30 AG086401 (PI Erik Roberson, MD, PhD), P30 AG086404 (PI Gary Rosenberg, MD), P30 AG086403 (PI Angela Jefferson, PhD), P30 AG072958 (PIs Heather Whitson, MD, Gwenn Garden, MD, PhD), P30 AG072959 (PI Jagan Pillai, MD, PhD), P30 AG092752 (Ihab Hajjar, MD, MS).

\medskip

\dataset{SCAN} The NACC database is funded by NIA/NIH Grant U24 AG072122. SCAN is a multi-institutional project that was funded as a U24 grant (AG067418) by the National Institute on Aging in May 2020. Data collected by SCAN and shared by NACC are contributed by the NIA-funded ADRCs as follows: Arizona Alzheimer’s Center - P30 AG072980 (PI: Eric Reiman, MD); R01 AG069453 (PI: Eric Reiman (contact), MD); P30 AG019610 (PI: Eric Reiman, MD); and the State of Arizona which provided additional funding supporting our center; Boston University - P30 AG013846 (PI Neil Kowall MD); Cleveland ADRC - P30 AG062428 (James Leverenz, MD); Cleveland Clinic, Las Vegas – P20AG068053; Columbia - P50 AG008702 (PI Scott Small MD); Duke/UNC ADRC – P30 AG072958; Emory University - P30AG066511 (PI Levey Allan, MD, PhD); Indiana University - R01 AG19771 (PI Andrew Saykin, PsyD); P30 AG10133 (PI Andrew Saykin, PsyD); P30 AG072976 (PI Andrew Saykin, PsyD); R01 AG061788 (PI Shannon Risacher, PhD); R01 AG053993 (PI Yu-Chien Wu, MD, PhD); U01 AG057195 (PI Liana Apostolova, MD); U19 AG063911 (PI Bradley Boeve, MD); and the Indiana University Department of Radiology and Imaging Sciences; Johns Hopkins - P30 AG066507 (PI Marilyn Albert, Phd.); Mayo Clinic - P50 AG016574 (PI Ronald Petersen MD PhD); Mount Sinai - P30 AG066514 (PI Mary Sano, PhD); R01 AG054110 (PI Trey Hedden, PhD); R01 AG053509 (PI Trey Hedden, PhD); New York University - P30AG066512-01S2 (PI Thomas Wisniewski, MD); R01AG056031 (PI Ricardo Osorio, MD); R01AG056531 (PIs Ricardo Osorio, MD; Girardin Jean-Louis, PhD); Northwestern University - P30 AG013854 (PI Robert Vassar PhD); R01 AG045571 (PI Emily Rogalski, PhD); R56 AG045571, (PI Emily Rogalski, PhD); R01 AG067781, (PI Emily Rogalski, PhD); U19 AG073153, (PI Emily Rogalski, PhD); R01 DC008552, (M.-Marsel Mesulam, MD); R01 AG077444, (PIs M.-Marsel Mesulam, MD, Emily Rogalski, PhD); R01 NS075075 (PI Emily Rogalski, PhD); R01 AG056258 (PI Emily Rogalski, PhD); Oregon Health and Science University - P30 AG066518 (PIs Lisa Silbert, MD, Kevin Duff, PhD); R56 AG074321 (PI Jeffrey Kaye, MD); Rush University - P30 AG010161 (PI David Bennett MD); Stanford – P30AG066515; P50 AG047366 (PI Victor Henderson MD MS); University of Alabama, Birmingham – P20; University of California, Davis - P30 AG10129 (PI Charles DeCarli, MD); P30 AG072972 (PI Charles DeCarli, MD); University of California, Irvine - P50 AG016573 (PI Frank LaFerla PhD); University of California, San Diego - P30AG062429 (PI James Brewer, MD, PhD); University of California, San Francisco - P30 AG062422 (Rabinovici, Gil D., MD); University of Kansas - P30 AG035982 (Russell Swerdlow, MD); University of Kentucky - P30 AG028283-15S1 (PIs Linda Van Eldik, PhD and Brian Gold, PhD); University of Michigan ADRC - P30AG053760 (PI Henry Paulson, MD, PhD) P30AG072931 (PI Henry Paulson, MD, PhD) Cure Alzheimer's Fund 200775 - (PI Henry Paulson, MD, PhD) U19 NS120384 (PI Charles DeCarli, MD, University of Michigan Site PI Henry Paulson, MD, PhD) R01 AG068338 (MPI Bruno Giordani, PhD, Carol Persad, PhD, Yi Murphey, PhD) S10OD026738-01 (PI Douglas Noll, PhD) R01 AG058724 (PI Benjamin Hampstead, PhD) R35 AG072262 (PI Benjamin Hampstead, PhD) W81XWH2110743 (PI Benjamin Hampstead, PhD) R01 AG073235 (PI Nancy Chiaravalloti, University of Michigan Site PI Benjamin Hampstead, PhD) 1I01RX001534 (PI Benjamin Hampstead, PhD) IRX001381 (PI Benjamin Hampstead, PhD); University of New Mexico - P20 AG068077 (Gary Rosenberg, MD); University of Pennsylvania - State of PA project 2019NF4100087335 (PI David Wolk, MD); Rooney Family Research Fund (PI David Wolk, MD); R01 AG055005 (PI David Wolk, MD); University of Pittsburgh - P50 AG005133 (PI Oscar Lopez MD); University of Southern California - P50 AG005142 (PI Helena Chui MD); University of Washington - P50 AG005136 (PI Thomas Grabowski MD); University of Wisconsin - P50 AG033514 (PI Sanjay Asthana MD FRCP); Vanderbilt University – P20 AG068082; Wake Forest - P30AG072947 (PI Suzanne Craft, PhD); Washington University, St. Louis - P01 AG03991 (PI John Morris MD); P01 AG026276 (PI John Morris MD); P20 MH071616 (PI Dan Marcus); P30 AG066444 (PI John Morris MD); P30 NS098577 (PI Dan Marcus); R01 AG021910 (PI Randy Buckner); R01 AG043434 (PI Catherine Roe); R01 EB009352 (PI Dan Marcus); UL1 TR000448 (PI Brad Evanoff); U24 RR021382 (PI Bruce Rosen); Avid Radiopharmaceuticals / Eli Lilly; Yale - P50 AG047270 (PI Stephen Strittmatter MD PhD); R01AG052560 (MPI: Christopher van Dyck, MD; Richard Carson, PhD); R01AG062276 (PI: Christopher van Dyck, MD); 1Florida - P30AG066506-03 (PI Glenn Smith, PhD); P50 AG047266 (PI Todd Golde MD PhD)

\medskip

\dataset{Healthy MR Database} The MR brain images from healthy volunteers used in this paper were collected and made available by the CASILab at The University of North Carolina at Chapel Hill and were distributed by the MIDAS Data Server at Kitware, Inc.

\medskip

\dataset{U.S. POINTER} Data collection and sharing for this project was funded by the U.S. POINTER Neuroimaging Ancillary Study (National Institutes of Health Award Number R01AG062689). The grantee organization is The Regents of the University of California, and the study is coordinated by Wake Forest University Health Sciences U.S. POINTER Coordinating Center. POINTER Imaging data are disseminated by the Laboratory of Neuro Imaging at the University of Southern California. The U.S. POINTER study is funded by the Alzheimer's Association (AA-19-611541).

\medskip

\dataset{MCSA} Data used in preparation of this article were shared by the Mayo Clinic Study of Aging (MCSA). The MCSA is funded by the following sources: NIH U01 AG006786, R01 AG034676, R37 AG011378, R01 AG041851, R01 NS097495, R01 AG056366, R01 AG068206, P30 AG062677, GHR Foundation, Elsie and Marvin Dekelboum Family Foundation, Liston Award, Schuler Foundation, Alexander Foundation, Mayo Foundation for Medical Education and Research.

\medskip

\dataset{OASIS-4}  Data were provided in part by OASIS-4: Clinical Cohort: Principal Investigators: T. Benzinger, L. Koenig, P. LaMontagne.

\medskip

\dataset{VITA, WMH-AD, I-ADNI, EDSD} Data collection, sharing and pipelines development for this project was partially supported by the Italian Ministry of Health, under the IRCCS Research Program - Ricerca Corrente 2022-2023-2024-2025, Linea n. 2 ``Piattaforme elettroniche per analisi di immagini cerebrali''.

\end{appendices}

\end{document}